\documentclass{article}
\usepackage[T1]{fontenc}
\usepackage{iclr2027_conference,times}

\usepackage{amsmath,amsfonts,bm}

\def\eqref#1{equation~\ref{#1}}

\def\1{\bm{1}}

\DeclareMathAlphabet{\mathsfit}{\encodingdefault}{\sfdefault}{m}{sl}
\SetMathAlphabet{\mathsfit}{bold}{\encodingdefault}{\sfdefault}{bx}{n}

\usepackage{hyperref}
\usepackage{url}
\usepackage{booktabs}
\usepackage{amsfonts}
\usepackage{amsmath,amssymb}
\usepackage{nicefrac}
\usepackage{microtype}
\usepackage{xcolor}
\usepackage{textcomp}
\definecolor{matplotlibblue}{RGB}{31,119,180}

\usepackage{enumitem}
\usepackage{tabularx}
\usepackage{algorithm}
\usepackage{algpseudocode}
\usepackage{multirow}
\usepackage{graphicx} 
\usepackage{pgfplots}
\pgfplotsset{compat=1.18}
\usepackage{cleveref}
\usepackage{longtable}
\usepackage{booktabs}
\usepackage{caption}
\usepackage{makecell}

\usepackage{listings}

\lstdefinestyle{promptstyle}{
  basicstyle=\scriptsize\ttfamily,
  breaklines=true,
  breakatwhitespace=true,
  breakindent=0pt,
  frame=single,
  framerule=0.3pt,
  rulecolor=\color{gray!50},
  framesep=3pt,
  backgroundcolor=\color{gray!5},
  showstringspaces=false,
  columns=fullflexible,
  keepspaces=true,
  upquote=true,
  xleftmargin=0pt,
  xrightmargin=0pt,
  aboveskip=10pt,
  belowskip=10pt,
}
\usepackage{tikz}
\usetikzlibrary{arrows.meta,positioning,fit,calc}

\title{OrderCover: Structure-Aware Budgeted Search over Prompt-Component Orders}

\author{Phong Do$^{1}$, Arshad Jhumka$^{2}$, Gabriele Pergola$^{1}$ \\
$^{1}$Department of Computer Science, University of Warwick \\ $^{2}$School of Computer Science, University of Leeds \\
\texttt{\{phong.do,gabriele.pergola.1\}@warwick.ac.uk} \\
\texttt{h.a.jhumka@leeds.ac.uk}
}

\iclrfinalcopy
\begin{document}
\raggedbottom

\maketitle

\begin{abstract}
Prompt optimization typically rewrites instructions or selects demonstrations,
although reordering existing components can change model behavior while keeping
their text fixed. We formulate fixed-content prompt-order optimization and
introduce \textsc{OrderCover}, a budgeted method that selects candidate
permutations using structural feature coverage and Kendall-distance separation.
Candidate construction uses only permutation structure, without labels, logits,
gradients, or model scores. We evaluate \textsc{OrderCover} through complete
landscapes across 10 tasks and 7 models, held-out application prompts, and
composition with GEPA and MIPROv2. In the controlled suite, \textsc{OrderCover}
improves the original Anchor by 3.35 percentage points, recovers 82.99\% of the
available Anchor-to-Oracle headroom, and exceeds budget-matched Random by 0.46
points; with selection and evaluation on disjoint example halves, these gains are 2.70 and 0.44 points. On application prompts, it improves Anchor in 12 of 15 cells, although
the aggregate confidence interval includes zero. After content optimization,
order search adds 1.48 points on average across 24 cells and improves 19 of
them. Order headroom persists for strong starting orders and after content optimization, although the advantage over budget-matched Random is modest. \textsc{OrderCover} offers a transparent, content-preserving post-processing step for prompts whose components can be moved as whole units.

\end{abstract}

\section{Introduction}
\label{sec:introduction}

Prompts combine instructions, constraints, label definitions, demonstrations,
tool descriptions, retrieved context, and instance inputs into an ordered
context. Reordering these components can change model behavior even when their
text is unchanged
\citep{lu2022fantastically,sclar2024quantifyinglanguagemodelssensitivity,
mao2024prompt,guan2025ordereffect,liu2023lostmiddle}. Yet prompt optimization
typically rewrites instructions or selects demonstrations, while component
order is inherited from an author, template, or optimizer. We treat order as a
separate optimization variable.

We study fixed-content prompt-order optimization: given fixed prompt
components and a limited evaluation budget, which component orders should be
tested? Exhaustive search grows factorially, while uniform random search
ignores structure shared across permutations. Order search is meaningful only
when components can be moved without breaking the prompt, since schemas,
scoped markup, and cross-references can make some text unsafe to move. We
therefore enforce structural validity when constructing components rather than as
constraints on orders: each component preserves its text exactly, the
components must reconstruct the original prompt, and search permutes them as
whole units. Prompts that would require constraints between components fall
outside our scope.

We introduce \textsc{OrderCover}, a structure-aware budgeted selector. It
represents each order through precedence, directed-adjacency, and coarse-position
features, then greedily selects candidates that expand feature coverage while
remaining separated under Kendall distance. Candidate construction uses only
permutation structure, without labels, logits, gradients, or model scores.

Across complete landscapes for 10 tasks and 7 models, \textsc{OrderCover}
improves the original Anchor by 3.35 percentage points, captures 82.99\% of the
available Anchor-to-Oracle headroom, and exceeds budget-matched Random by 0.46
points. On held-out application prompts, it improves Anchor in 12 of 15 cells;
after GEPA or MIPROv2, order search adds 1.48 points on average across 24 cells.
The opportunity is not confined to weak starting orders, but gains remain
heterogeneous and the structure-aware advantage over Random is smaller than the
broader benefit of treating order as searchable.

\begin{figure}[t]
\centering
\begin{minipage}[t]{0.54\linewidth}
\centering
\vspace{0pt}
\begin{tikzpicture}[
  cbox/.style ={draw, rounded corners=1pt, minimum height=5mm,
                minimum width=0.95cm, font=\tiny, inner sep=1.5pt},
  cID/.style  ={cbox, fill=blue!15},
  cDir/.style ={cbox, fill=green!18},
  cOut/.style ={cbox, fill=yellow!30},
  cLab/.style ={cbox, fill=orange!20},
  cEx/.style  ={cbox, fill=purple!20},
  cIns/.style ={cbox, fill=gray!30},
  stage/.style={font=\scriptsize\bfseries, anchor=west}
]
\node[stage] (lA) at (0,0) {(a) Raw prompt $p$};
\node[draw, rounded corners=2pt, fill=gray!10,
      minimum width=6.95cm, minimum height=5mm,
      anchor=north west, font=\tiny\itshape] (raw) at (0,-0.32)
  {\ \ undifferentiated text (content shown in panel (e))};
\node[stage, anchor=north west] (lB) at (0,-0.90) {(b) Typed spans $c_1,\ldots,c_7$};
\node[cID,  anchor=north west] (c1) at (0,-1.40) {$c_1$:ID};
\node[cDir, right=0.7mm of c1]   (c2) {$c_2$:Dir};
\node[cOut, right=0.7mm of c2]   (c3) {$c_3$:Out};
\node[cLab, right=0.7mm of c3]   (c4) {$c_4$:Lab};
\node[cEx,  right=0.7mm of c4]   (c5) {$c_5$:Ex};
\node[cEx,  right=0.7mm of c5]   (c6) {$c_6$:Ex};
\node[cIns, right=0.7mm of c6]   (c7) {$c_7$:Ins};
\node[stage, anchor=north west] (lC) at (0,-2.05) {(c) Grouped components $g_1,\ldots,g_6$};
\node[cID,  anchor=north west] (g1)  at (0,-2.55) {$g_1$:ID};
\node[cDir, right=0.7mm of g1]   (g2)  {$g_2$:Dir};
\node[cOut, right=0.7mm of g2]   (g3)  {$g_3$:Out};
\node[cLab, right=0.7mm of g3]   (g4)  {$g_4$:Lab};
\node[cEx,  right=0.7mm of g4]   (g5a) {$c_5$};
\node[cEx,  right=0.7mm of g5a]  (g5b) {$c_6$};
\node[cIns, right=0.7mm of g5b]  (g6)  {$g_6$:Ins};
\node[draw, dashed, rounded corners=2pt, fit=(g5a)(g5b), inner sep=1pt,
      label={[font=\tiny\bfseries, xshift=2pt]below:$g_5$}] {};
\node[stage, anchor=north west] (lD) at (0,-3.15) {(d) Reordered variant $v_\pi$};
\node[cEx,  anchor=north west] (v1) at (0,-3.65) {$g_5$:Ex};
\node[cOut, right=0.7mm of v1]   (v2) {$g_3$:Out};
\node[cID,  right=0.7mm of v2]   (v3) {$g_1$:ID};
\node[cDir, right=0.7mm of v3]   (v4) {$g_2$:Dir};
\node[cLab, right=0.7mm of v4]   (v5) {$g_4$:Lab};
\node[cIns, right=0.7mm of v5]   (v6) {$g_6$:Ins};
\end{tikzpicture}
\end{minipage}\hfill
\begin{minipage}[t]{0.44\linewidth}
\centering
\vspace{0pt}
{\scriptsize\bfseries (e) Worked example}\par\smallskip
\scriptsize
\setlength{\tabcolsep}{3pt}
\renewcommand{\arraystretch}{1.05}
\begin{tabularx}{\linewidth}{@{}llXc@{}}
\toprule
\textbf{Span} & \textbf{Type} & \textbf{Text snippet} & \textbf{Group} \\
\midrule
$c_1$ & \texttt{ID}   & ``You are given a customer review.''                        & $g_1$ \\
$c_2$ & \texttt{Dir}    & ``Decide whether the review is positive or negative.''     & $g_2$ \\
$c_3$ & \texttt{Out}   & ``Answer with only \texttt{positive} or \texttt{negative}.''& $g_3$ \\
$c_4$ & \texttt{Lab}    & ``Use \texttt{positive} for favorable sentiment\ldots''     & $g_4$ \\
$c_5$ & \texttt{Ex}     & ``Review: `I loved it.'\,''                                 & \multirow{2}{*}{$g_5$} \\
$c_6$ & \texttt{Ex}     & ``Answer: positive.''                                       &                       \\
$c_7$ & \texttt{Ins}  & ``Review: \{\{input\}\}''                                   & $g_6$ \\
\bottomrule
\end{tabularx}
\end{minipage}
\caption{\textbf{From a raw prompt $p$ to a permuted variant.}
\textbf{(a)-(b)} \textsc{LLMDecompose} partitions $p$ into typed spans $c_1,\ldots,c_7$ (box colour encodes type).
\textbf{(c)} \textsc{LLMGroup} bundles adjacent same-type spans $c_5,c_6$ into one movable unit $g_5$ (dashed); other spans map one-to-one. Neither stage rewrites text.
\textbf{(d)} A prompt variant permutes grouped components; text inside each $g_j$ is unchanged.
\textbf{(e)} Tabular form of the same example: seven spans $\to$ six components, anchor $\pi^{0}=(g_1,\ldots,g_6)$, $|\Pi_M|=6!=720$ variants. Type abbreviations are defined in \ref{sec:fix_content_prompt_order_optimization}.}
\label{fig:structuralization-pipeline}
\end{figure}

\paragraph{Contributions.}
We contribute: (i) a fixed-content formulation in which validated, exact-text
components are permuted as whole units, with prompts requiring cross-component
constraints explicitly out of scope; (ii) \textsc{OrderCover}, a structure-aware selector for budgeted
permutation search; (iii) exhaustive and held-out evaluation spanning controlled,
application, and post-optimization settings; and (iv) analyses of anchor quality,
structuralization sensitivity, landscape movement, transfer, and failure cases.

\section{Related Work}
\label{sec:related-work}

\subsection{Prompt Order and Position Sensitivity}
Language models are sensitive not only to prompt content but also to where
that content appears. Prior work has documented substantial variation under
prompt formatting changes, instruction ordering, and context-position effects
\citep{sclar2024quantifyinglanguagemodelssensitivity, mao2024prompt,
guan2025ordereffect, liu2023lostmiddle}, while \citet{lu2022fantastically}
search over few-shot example orders using model-derived criteria. Concurrent work uses landscape diagnostics for permutation search
\citep{mambwe2026prismpredictiveprotocolpermutation}, while other approaches marginalize permutations or
train for consistency \citep{huang-etal-2026-permutation,zheng-etal-2026-mitigating}. We study a
different setting: heterogeneous, semantically movable prompt components whose
text remains fixed. Our question is how to construct a small evaluation
portfolio using only permutation structure, before any labels, logits, or
model scores are consulted.

\subsection{Prompt Optimization}
Prompt optimization methods search for better instructions, demonstrations, or program prompts. Gradient-inspired and LLM-driven methods such as APO and OPRO rewrite prompt text directly \citep{pryzant2023automaticpromptoptimizationgradient, yang2024opro}; DSPy-style optimizers such as BootstrapFewShot and MIPRO search over demonstrations and instruction candidates for modular language-model programs \citep{khattab2024dspy, opsahlong2024mipro}; and newer optimizers such as GEPA optimize prompts through reflective or feedback-driven proposal loops \citep{agrawal2026gepa}. GrIPS includes phrase-level swaps, but edits and scores instructions rather than
selecting unchanged component orders \citep{prasad-etal-2023-grips}. These approaches are content-changing: their output can differ from the input prompt in wording, examples, formatting, and structure. We study a complementary question. Once such an optimizer has produced a prompt, does the fixed text still have useful order headroom? If yes, order search can be applied after content optimization without asking the optimizer to produce new text.

\subsection{Structured Prompt Representations}

Several lines of work treat prompts as structured objects rather than flat strings. Prompt-template analyses decompose prompts into functional parts such as task descriptions, constraints, examples, and instance inputs \citep{mao2025prompttemplates}; Adaptive Prompting composes discrete prompting techniques and predicts an input-specific composition \citep{spliethover-etal-2025-adaptive}; modular LM programming frameworks render prompts from program components \citep{khattab2024dspy}; and PromptAnatomy studies the effects of modifying or perturbing individual prompt components \citep{zheng2025promptanatomy}. We use structure for a narrower purpose: to define valid movable components for fixed-content order search. Our representation therefore requires exact-text preservation, and we apply order search only to prompts whose components can be moved as whole units without breaking the prompt.

\section{Fixed-Content Prompt-Order Optimization}
\label{sec:method-space}

This section defines the fixed-content search space used throughout the paper.
Given a raw prompt, we produce a validated ordered list of grouped
components: contiguous text blocks whose text and internal order remain fixed.
Order search operates over permutations of the resulting grouped components while preserving their text and internal order. Figure~\ref{fig:structuralization-pipeline}
illustrates the structuralization pipeline and records the same worked example
in tabular form (panel (e)).

This fixed-content representation is the controlled intervention used throughout the paper: downstream variants differ only in component order, while component text and within-component order are preserved.

\subsection{From Raw Prompt to Grouped Components}
\label{sec:fix_content_prompt_order_optimization}

Let $p$ denote a raw prompt template. We convert $p$ into candidate
movement units through two stages.

\paragraph{Typed-span decomposition:}
An LLM-assisted decomposer partitions $p$ into an ordered sequence of
contiguous typed spans
$C(p)=(c_1,\ldots,c_K)$, where $c_i=(s_i,\tau_i)$ consists of a
verbatim text span $s_i$ and a type $\tau_i\in\mathcal{T}$.
The nine types, adapted from prior prompt-template
analysis~\citep{mao2025prompttemplates}, are
\texttt{Role}, \texttt{InputDescription}, \texttt{Directive},
\texttt{OutputFormatting}, \texttt{LabelSemantics},
\texttt{Constraints}, \texttt{AuxiliaryHints}, \texttt{Examples},
and \texttt{InstanceInput}. Appendix~\ref{app:component-taxonomy}
provides their operational definitions and boundary rules.

\paragraph{Grouping into candidate movement units:}
Typed spans can be too fine-grained to reorder independently; for
example, an example input and its answer should remain together. An
LLM-assisted grouper therefore maps $C(p)$ to
\[
G(p)=\textsc{BuildGroups}(C(p))=(g_1,\ldots,g_M), \qquad M\le K,
\]
where each $g_j$ is a contiguous bundle of one or more adjacent spans
that form a cohesive unit. Deterministic checks validate the proposed
types and group boundaries and require that concatenating the spans and
groups in their original order reconstructs $p$ exactly. Thus,
structuralization changes only the granularity at which order may vary;
it neither edits prompt text nor changes within-group order.

Implementation details, exact LLM prompts, validation rules, and
candidate-pool pass rates are provided in
Appendices~\ref{app:decomposition-protocol}--\ref{app:llm-prompts}. Each resulting group is treated as a movable unit: its text and internal
span order remain fixed, while the groups may be permuted. Henceforth, we
refer to the grouped components $g_j$ simply as \emph{components}.

\subsection{Fixed-Content Order Space and Evaluation Objective}

Given $G(p)=(g_1,\ldots,g_M)$, let $\mathfrak{S}_M$ denote the full set of
$M!$ component permutations. We treat every grouped component as movable as
a whole and use the complete permutation space
\begin{equation}
\Pi(p)=\mathfrak{S}_M.
\end{equation}
Grouping preserves dependencies within each component because its text and
internal span order are never changed. The current formulation does not impose
additional movement or precedence constraints after grouping; prompts for
which particular groups must remain fixed or cross-group dependencies must be
preserved fall outside its scope. Validity is thus enforced when components are constructed
(Section~\ref{sec:fix_content_prompt_order_optimization}), so every
$\pi\in\Pi(p)$ is a structurally valid order, including instance-first orders; structural validity does not by itself guarantee that cross-group references remain coherent (Appendix~\ref{app:semantic-audit}).

For any $\pi\in\Pi(p)$, let
$v_\pi=\textsc{Linearize}(G(p),\pi)$ denote the prompt obtained by concatenating
the component texts according to $\pi$, and define
$\mathcal{V}(p)=\{v_\pi:\pi\in\Pi(p)\}$. Every variant contains the same
component texts and preserves within-component order; only their presentation
order changes.

For a model $m$ and prompt $v$ evaluated on dataset $\mathcal{D}_t$ using
metric $\ell$, we define
\begin{equation}
\label{eq:exhaustive_search_optimum}
    S(v,m,t)
    =
    \frac{1}{|\mathcal{D}_t|}
    \sum_{(x,y)\in\mathcal{D}_t}
    \ell\big(m(v,x),y\big),
    \qquad
    v^*
    =
    \operatorname*{arg\,max}_{v\in\mathcal{V}(p)}
    S(v,m,t).
\end{equation}
The \textbf{Anchor} prompt
$v_{\mathrm{anchor}}=v_{\pi^0}$ uses the original component order $\pi^0$.

Exhaustive evaluation becomes impractical as the order space grows. Given a
budget $B$, let $\mathcal{E}_B\subseteq\mathcal{V}(p)$ denote the set of
variants selected by a search policy, with $|\mathcal{E}_B|\le B$. After
evaluating only these variants, the policy returns
\begin{equation}
\label{eq:budgeted_search}
    \widehat{v}_B
    =
    \operatorname*{arg\,max}_{v\in\mathcal{E}_B}
    S(v,m,t),
    \qquad
    \mathcal{E}_B\subseteq\mathcal{V}(p),
    \quad
    |\mathcal{E}_B|\le B.
\end{equation}
The search problem is therefore to construct $\mathcal{E}_B$ so that
$S(\widehat{v}_B,m,t)$ is high without evaluating variants outside this set.
Section~\ref{section:CoverOrder} instantiates this budgeted search with a
structure-only policy that prioritizes structural coverage and diversity among
the selected orders.

\section{OrderCover: Budgeted Search over Prompt Orders}
\label{section:CoverOrder}

Section~\ref{sec:method-space} defines a fixed-content order space in which
every prompt variant contains the same components and differs only in their
order. The remaining question is algorithmic: under a budget of only
$B$ prompt evaluations, which orders should we test? We address this with
\textsc{OrderCover}, a structure-only search method that scores each candidate
order by (i) how many new structural patterns it adds beyond the orders already
selected and (ii) how far it is from those already selected orders.

The goal is therefore not to generate new prompt text, but to choose a small set of informative orders from the fixed permutation space before any model evaluation.

\subsection{Structural Representation of Prompt Orders}
\label{subsec:information_of_order}

\textsc{OrderCover} constructs its candidate set without observing task
labels, model outputs, or candidate scores. It therefore represents each
order using only relations among component identities. For a permutation
$\pi\in\Pi(p)$ over $M$ components, let $\pi^{-1}(i)$ denote the position
of component $i$, and let $[M]=\{1,\ldots,M\}$.

We encode three complementary aspects of an order:
\emph{precedence}, which captures global pairwise order;
\emph{directed adjacency}, which captures local transitions between
neighboring components; and \emph{coarse position}, which records the
region of the component sequence occupied by each component. Formally,
\begin{align}
F_{\mathrm{prec}}(\pi)
    &= \{(i\prec j) \mid i,j\in[M],\ i\neq j,\
        \pi^{-1}(i)<\pi^{-1}(j)\}, \nonumber\\
F_{\mathrm{adj}}(\pi)
    &= \{(i\triangleright j) \mid i,j\in[M],\
        \pi^{-1}(j)=\pi^{-1}(i)+1\}, \nonumber\\
F_{\mathrm{pos}}(\pi)
    &= \{(i,b_\pi(i)) \mid i\in[M]\},
\end{align}
where $b_\pi(i)\in\{1,\ldots,A\}$ assigns component $i$ to one of
$A$ equal-width position buckets. We use $A=3$, corresponding to coarse
early, middle, and late regions; Appendix~\ref{app:distance-details}
gives the exact definition.

The structural representation of $\pi$ is
\[
F(\pi)
=
F_{\mathrm{prec}}(\pi)
\cup F_{\mathrm{adj}}(\pi)
\cup F_{\mathrm{pos}}(\pi).
\]
For a selected set of orders $E$, let
\[
C(E)=\bigcup_{\rho\in E}F(\rho)
\]
denote the features already covered. The coverage gain of a candidate
$\pi$ is therefore $|F(\pi)\setminus C(E)|$.

Coverage alone does not control how dispersed the selected orders are
within the permutation space. We measure separation using normalized
Kendall distance,
\begin{equation}
\bar d_K(\pi,\rho)
=
\frac{d_K(\pi,\rho)}{\binom{M}{2}},
\end{equation}
where $d_K(\pi,\rho)$ counts the pairwise order relations on which
$\pi$ and $\rho$ disagree, equivalently the minimum number of adjacent
swaps required to transform one order into the other
\citep{kendall1938rank}. The next subsection combines feature coverage
and nearest-neighbor Kendall separation to construct the evaluation
set.

These descriptors are not assumed to predict model performance or to
exhaust all order effects. They provide a model-independent criterion
for distributing a limited evaluation budget across orders with
different global, local, and positional structure.

\subsection{How \textsc{OrderCover} Chooses the Next Order}

The search begins from the anchor order together with a small deterministic seed set of local and non-local variants. After that, \textsc{OrderCover} builds the evaluation set greedily. At any step, let $E$ denote the set of orders already selected. For any unevaluated candidate $\pi \notin E$, we score
it by
\begin{equation}
\mathrm{Score}(\pi \mid E) = |F(\pi)\setminus C(E)| + \lambda |F(\pi)| \min_{\rho \in E} \bar d_K(\pi,\rho),
\end{equation}
subject to approximately balanced allocation across the four
anchor-distance buckets defined in
Appendix~\ref{app:distance-details}. For a fixed prompt, $|F(\pi)|$ is
constant across candidate orders and places the coverage and separation
terms on comparable scales. We select $\lambda=0.6$ on the five-model
subset of the controlled suite (50 of the 70 task--model pairs) and keep it
fixed without retuning for the two remaining models and for the realistic
and post-optimization suites. Appendix~\ref{app:lambda-sensitivity} reports
the corresponding sensitivity analysis.

The two terms balance breadth (new structural patterns relative to $C(E)$) and diversity (Kendall distance from the nearest already-selected order); Appendix~\ref{app:section4} works through one greedy step on a four-component example.

Importantly, this procedure is entirely structure-only: before model evaluation, it uses no labels, logits, gradients, or prompt scores. Its decisions depend only on the combinatorial structure of the permutation space. Appendix~\ref{app:section4} gives the formal notation, bucket thresholds, initialization details, and implementation notes.

\section{Experimental Design}
\label{sec:experiments}

We evaluate \textsc{OrderCover} in three regimes: complete controlled
landscapes, prompts from real applications, and prompts produced by content
optimizers. Within each experimental cell, all methods use the same
componentization, order space $\Pi(p)$, decoding configuration, and data
split. \textbf{Anchor} denotes the original order; \textbf{Random} samples
valid orders uniformly without replacement; and \textbf{Oracle} denotes the
best order in a complete landscape. \textsc{OrderCover} includes Anchor and
uses budget $B=\min(M^2,M!)$; whenever Random is reported, it also includes
Anchor and receives the same budget.

\subsection{Controlled Enumerable Suite}
\label{subsec:controlled-suite}

The controlled suite contains eight Super-NaturalInstructions
tasks~\citep{wang-etal-2022-super}, plus ARC-Challenge~\citep{clark2018think}
and MMLU-Pro~\citep{wang2024mmlu}. We evaluate seven checkpoints: Llama-3.1-8B and
Llama-3.3-70B~\citep{grattafiori2024llama},
Ministral-3-8B~\citep{liu2026ministral}, Qwen3.5-9B and
Qwen3.5-35B-A3B (abbreviated Qwen3.5-35B)~\citep{qwen35blog},
Gemma-4-31B~\citep{team2026gemma}, and
gpt-oss-120b~\citep{agarwal2025gpt}, yielding 70 task--model pairs. Each
prompt has at most six validated components, allowing us to evaluate
every valid order on a fixed evaluation set. Oracle therefore provides an
exact descriptive ceiling, not a deployable baseline.
Appendix~\ref{app:controlled-task-map} gives the task map, component counts,
and metrics.

\subsection{Realistic Prompt Suite}
\label{subsec:realistic-suite}

The realistic suite uses five prompts from public application repositories
documented by \citet{mao2025prompttemplates}: Steamship, LlamaIndex,
DataCopilot, CASALIOY, and Indexify. They cover classification, text-to-SQL,
contextual QA, and retrieval-augmented QA. We evaluate all five prompts with
Gemma-4-31B, Ministral-3-8B, and GPT-5.6
Terra\footnote{\url{https://developers.openai.com/api/docs/models/gpt-5.6-terra}},
yielding 15 template--model cells. Each method selects an order on development data, and the frozen order is
evaluated on the disjoint test split. We report Anchor, Random, and \textsc{OrderCover},
but not Oracle. Appendix~\ref{app:realistic-template-details} gives prompt
provenance, datasets, metrics, and audit records.

\subsection{Content-Optimized Prompt Suite}
\label{subsec:optimized-suite}

The post-optimization suite crosses four SNI tasks, the same three models, and
GEPA~\citep{agrawal2026gepa} or MIPROv2~\citep{opsahlong2024mipro}, yielding
24 task--model--optimizer cells. For each cell, we freeze the optimized
instruction, reorder only its instruction blocks, select on the development
split used by the optimizer, and evaluate the selected order once on the
untouched test split. The central comparison is Optimized versus
Optimized+\textsc{OrderCover}; a budget-matched Random arm
(Appendix~\ref{app:postopt-controls}) tests whether the selector adds
value beyond uniform order sampling.
Appendix~\ref{app:post-optimization-protocol} gives the tasks, splits,
optimizer settings, and saved prompt artifacts.

\paragraph{Evaluation and uncertainty.}
Target-model evaluation uses temperature $0$ in the realistic and
post-optimization suites and, in the controlled suite, for Gemma-4-31B and
gpt-oss-120b. The decoding parameters of the controlled-suite runs of the other
five models were not archived; all selectors are compared on the same stored
predictions. We
report task metrics, paired method differences, win/tie/loss counts, and 95\%
bootstrap intervals. The controlled intervals resample tasks and models; the realistic-suite
intervals use hierarchical paired resampling, while the post-optimization
intervals resample cell-level paired differences unless marked as crossed
task/model intervals.
Full details on splits, seeds, resampling, parsing, and cost reporting appear in
Appendix~\ref{app:selection-uncertainty}.

\section{Results}
\label{sec:results}

\subsection{Controlled Evaluation: Headroom and Budgeted Recovery}
\label{sec:controlled-results}
\label{subsec:order-headroom}
\label{subsec:controlled-search-quality}

The complete permutation landscapes first quantify how much performance
is available from component order alone. Across the 70 task--model
pairs, Anchor averages 64.03\% accuracy, whereas exhaustive Oracle
selection averages 68.00\%, corresponding to 3.97 percentage points of
order headroom (95\% two-way bootstrap interval: $[2.35,5.99]$).
Oracle strictly improves on Anchor in 66 pairs and ties it in four.
Because all variants share the same component text, this gap is
attributable to order; since selection and scoring share one evaluation
set here, it is an in-sample ceiling. We report a held-out version of this comparison below, and
Sections~\ref{sec:realistic-results}--\ref{sec:optimizer-results} report held-out results on the other suites.

\begin{table*}[t]
\centering
\small
\setlength{\tabcolsep}{5pt}
\begin{tabular}{lrrrrr}
\toprule
\textbf{Method}
& \textbf{Acc.}
& \textbf{$\Delta$Anchor}
& \textbf{HC}
& \textbf{Oracle gap}
& \textbf{Oracle matches} \\
\midrule
Anchor                 & 64.03\% & 0.00  & 0.00\%   & 3.97 & 4/70  \\
Random                 & 66.92\% & +2.89 & 71.01\%  & 1.08 & 7/70  \\
\textsc{OrderCover}    & 67.38\% & +3.35 & 82.99\%  & 0.62 & 29/70 \\
Oracle                 & 68.00\% & +3.97 & 100.00\% & 0.00 & 70/70 \\
\bottomrule
\end{tabular}
\caption{Controlled-suite results at the matched evaluation budget
$B=M^2$. Accuracy, $\Delta$Anchor, and Oracle gap are reported in
percentage points. HC denotes Anchor-to-Oracle headroom captured,
averaged over the 66 pairs with non-zero headroom. Random is the mean
best-found score across 10{,}000 independently resampled candidate sets;
each set contains $B$ orders sampled without replacement and always
includes Anchor. All quantities are computed from unrounded scores.}
\label{tab:controlled-main}
\end{table*}

At the matched budget, \textsc{OrderCover} reaches 67.38\% accuracy,
improving on Anchor by 3.35 points (95\% interval: $[1.94,5.11]$) and
recovering 82.99\% of the available headroom. It strictly improves on
Anchor in 65 pairs and ties it in five; degradation is impossible in
this controlled setting because Anchor is included in the evaluated
candidate set. The selected score is 0.62 points below Oracle on
average and 0.10 points below at the median. \textsc{OrderCover}
matches Oracle in 29 pairs and lies within one point of it in 56.

Budget-matched Random reaches 66.92\% accuracy and recovers 71.01\% of the
available headroom. \textsc{OrderCover} adds 0.46 points over Random (95\%
interval: $[0.21,0.83]$), with 53 wins, 6 ties, and 11 losses. Thus, making
component order searchable accounts for most of the improvement over Anchor,
while structure-aware selection provides a smaller but reliable advantage at
the same budget. Further results and selector ablations appear in
Appendices~\ref{app:controlled-full} and~\ref{app:selector-ablation}.

To separate selection from scoring on the same landscapes, we select orders on
500 examples and score them on the other 500, averaged over 30 random splits
(Appendix~\ref{app:heldout-selection}). Under this held-out protocol,
\textsc{OrderCover} exceeds Anchor by 2.70 points ($[1.24,4.52]$) and Random by
0.44 points ($[0.17,0.77]$), but it is not separated from Kendall
farthest-first ($+0.02$, $[-0.46,0.56]$).
Appendix~\ref{app:reduced-budget} reports smaller budgets.

\subsection{OrderCover on Prompts from Real Applications}
\label{sec:realistic-results}
\label{subsec:realistic-performance}
\label{subsec:realistic-cost}

Table~\ref{tab:heldout-main}(a) summarizes the separate realistic-prompt
evaluation over five public application prompts and three models.
\textsc{OrderCover} improves over the repository-provided Anchor in 12 of
15 cells, ties in two, and is lower in one. The mean gain is 3.32 percentage
points (95\% hierarchical bootstrap interval: $[-0.43,8.69]$), with a
positive median gain of 2.23 points despite the heterogeneous effect sizes.
Relative to budget-matched Random search, \textsc{OrderCover} has a positive
point estimate in 14 of 15 cells, with a mean gain of 0.84 points
($[-0.02,1.13]$). These results indicate recurring order headroom in
application prompts, while the additional advantage over Random is generally
modest. Complete scores and output-validity checks appear
in Appendix~\ref{app:realistic-full}; Appendices~\ref{app:application-influence}
and~\ref{app:exhaustive-dev} report the influence of each application and a
comparison with exhaustive development-set selection.

\begin{table*}[t]
\centering
\small
\setlength{\tabcolsep}{5pt}

\begin{tabular}{lrrrrr}
\toprule
\multicolumn{6}{l}{
\textbf{(a) Realistic application prompts: 5 applications $\times$ 3 models}
} \\
\midrule
\textbf{Reference}
& \textbf{Cells}
& \textbf{Mean $\Delta$}
& \textbf{Median $\Delta$}
& \textbf{95\% CI}
& \textbf{W/T/L} \\
\midrule
Anchor & 15 & +3.32 & +2.23 & $[-0.43,8.69]$ & 12/2/1 \\
Random & 15 & +0.84 & +0.62 & $[-0.02,1.13]$ & 14/0/1 \\
\bottomrule
\end{tabular}

\vspace{5pt}

\begin{tabular}{lrrrrrr}
\toprule
\multicolumn{7}{l}{
\textbf{(b) Content-optimized prompts: 4 tasks $\times$ 3 models $\times$ 2 optimizers}
} \\
\midrule
\textbf{Optimizer}
& \textbf{Cells}
& \textbf{Optimized}
& \textbf{Opt.+OC}
& \textbf{Mean $\Delta$}
& \textbf{95\% CI}
& \textbf{W/T/L} \\
\midrule
GEPA     & 12 & 71.58 & 72.92 & +1.33 & $[+0.58,+2.21]$ & 9/3/0 \\
MIPROv2  & 12 & 69.29 & 70.92 & +1.63 & $[+0.88,+2.38]$ & 10/1/1 \\
All cells & 24 & 70.44 & 71.92 & +1.48 & $[+0.94,+2.06]$ & 19/4/1 \\
\bottomrule
\end{tabular}

\caption{Aggregate results from two held-out experiments; the panels are not
pooled. In panel (a), $\Delta$ is \textsc{OrderCover} minus the indicated
reference, with hierarchical-bootstrap intervals. In panel (b), $\Delta$ is
Optimized+\textsc{OrderCover} minus Optimized, with nonparametric
cell-bootstrap intervals. Scores and differences are percentages and
percentage points; W/T/L counts evaluation cells.}

\label{tab:heldout-main}
\end{table*}

\subsection{Order Search Complements Content Optimization}
\label{sec:optimizer-results}

We separately test whether content-optimized prompts retain order-level
headroom. This experiment uses four SNI tasks, three models, and two
optimizers, yielding 24 task--model--optimizer cells independent of the
realistic-prompt suite. For each cell, we freeze the prompt produced by GEPA
or MIPROv2 and apply \textsc{OrderCover} only to its component order.

As shown in Table~\ref{tab:heldout-main}(b), optimization raises mean held-out accuracy from 67.63\% for the corresponding Anchors to 70.44\%, after which
\textsc{OrderCover} increases it further to 71.92\%. The additional mean gain
is 1.48 percentage points ($[0.94,2.06]$), with 19 wins, four ties, and one loss. Gains occur with both GEPA ($+1.33$ points) and MIPROv2 ($+1.63$
points); the single loss is 0.5 points, ruling out a universal-improvement claim.

These results show that frozen content-optimized instructions can retain
order-level headroom. A budget-matched Random arm reaches 71.50\%, so
\textsc{OrderCover}'s $+0.42$-point margin over Random (crossed task/model
interval $[-0.44,1.21]$; 11/7/6 wins/ties/losses) does not establish selector
superiority in this regime (Appendix~\ref{app:postopt-controls}). Continuing the same
optimizer from the optimized instructions under a comparable development
budget instead reaches 69.77\%, 2.15 points below Optimized+\textsc{OrderCover}
(crossed interval $[-4.15,-0.60]$). Complete per-cell results, optimizer
configurations, component counts, budgets, and selected orders appear in
Appendix~\ref{app:optimizer-full}.

\section{Analysis and Discussion}
\label{sec:analysis}

\subsection{Is Order Search Limited to Weak Starting Prompts?}
\label{subsec:when-worthwhile}

Prior work has documented substantial variation across prompt orders and
formats~\citep{lu2022fantastically,
sclar2024quantifyinglanguagemodelssensitivity} and explored intrinsic proxies
such as prompt perplexity for identifying effective
prompts~\citep{gonen2023demystifying}. We ask a different practical question:
does a high starting accuracy indicate that little useful order headroom
remains?

Across the 70 controlled task--model pairs, Anchor accuracy is only weakly
correlated with Oracle--Anchor headroom, \textsc{OrderCover}--Anchor gain, and
\textsc{OrderCover}--Random gain; all corresponding Pearson coefficients have
absolute value at most 0.12, and all Spearman coefficients at most 0.20.
Absolute accuracy is therefore a poor diagnostic of remaining order headroom,
partly because it conflates task difficulty with the quality of the Anchor's
position within its own landscape.

We address this confound using each Anchor's tie-aware percentile in the
complete permutation landscape. Under fixed weak, medium, and strong tiers,
42 of 70 Anchors are strong, with a mean percentile of 83.65.
\textsc{OrderCover} nevertheless moves this group to the 96.86th percentile
and remains 2.14 percentage points above Anchor and 0.34 points above
budget-matched Random. Moreover, the largest mean gain over Anchor occurs in
the medium rather than the weak tier. The controlled improvements are thus
not driven only by poorly ordered starting prompts.

The separate post-optimization experiment provides convergent evidence that
prompts produced by GEPA or MIPROv2 can retain further order headroom
(Table~\ref{tab:heldout-main}(b)). Nevertheless, neither high Anchor accuracy,
a strong landscape rank, nor prior content optimization guarantees a useful
gain. The practical prerequisites remain components that can be moved as
whole units without breaking the prompt, and a development evaluation budget. Full correlation and tier breakdowns appear
in Appendix~\ref{app:controlled-full}.

\subsection{Sensitivity to Decomposition and Component Taxonomy}
\label{subsec:decomposition-sensitivity}

Because structuralization defines the order space, we test whether the studied
$M\leq6$ regime depends on the taxonomy or decomposition model. Under the
external taxonomy of \citet{mao2025prompttemplates}, 92.9\% of 2,149 parsed
application templates have at most six non-residual components, or 84.4\% when
the residual \texttt{others} category is conservatively counted as a component.
A weighted estimate from 200 templates processed with our operational taxonomy
gives 97.1\%. Both taxonomies therefore place most application prompts within
the regime studied here.

Holding the prompt text, taxonomy, instructions, and validators fixed, we rerun
structuralization on 209 prompts with gpt-oss-120b and
Qwen3.6-35B-A3B~\citep{qwen36_35b_a3b}. Agreement with the baseline on whether
$M\leq6$ is 93.8\% and 96.7\%, respectively, and both alternatives preserve
this regime for all ten controlled prompts. Exact counts are less stable,
mainly because of split and merge decisions. The evidence thus supports
stability of the component-count regime, not invariant segmentations, selected
orders, or gains. Appendix~\ref{app:structuralization-sensitivity} reports the
full distributions and disagreement audit.

\subsection{Movement through the Permutation Landscape}
\label{subsec:landscape-movement}

\begin{figure*}[t]
\centering
\includegraphics[width=0.8\textwidth]{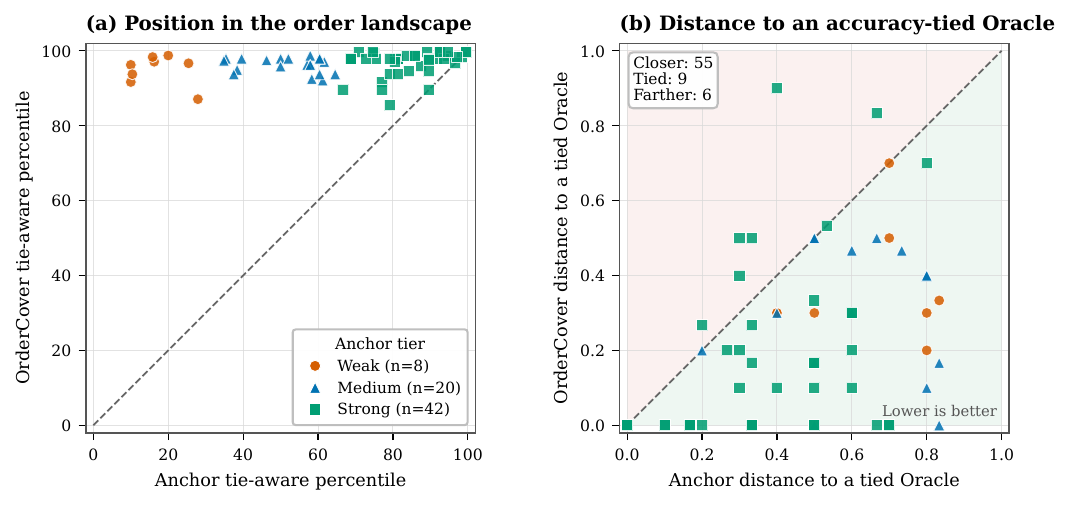}
\caption{Movement from Anchor to \textsc{OrderCover} in the 70 complete
permutation landscapes. \textbf{(a)} Tie-aware landscape percentiles; points
above the diagonal indicate movement to a better-scoring region. Colors and
markers denote weak, medium, and strong Anchor tiers. \textbf{(b)} Minimum
normalized Kendall distance to any accuracy-tied Oracle; points below the
diagonal move closer to an Oracle.}
\label{fig:order-landscape}
\end{figure*}

The complete landscapes reveal whether \textsc{OrderCover} merely finds a
small local improvement or reaches a high-performing region of the order
space. Across the 70 task--model pairs, the mean tie-aware percentile increases
from 67.02 for Anchor to 96.45 for \textsc{OrderCover}. The selected order lies
in the top decile in 65 pairs and the top 5\% in 52. Mean percentile movement
is 29.43 points (95\% two-way bootstrap interval: $[20.33,40.25]$), showing
that the fixed evaluation budget usually reaches a near-top region of the
complete landscape (Figure~\ref{fig:order-landscape}).

The minimum normalized Kendall distance to an accuracy-tied Oracle decreases
from 0.446 for Anchor to 0.210 for \textsc{OrderCover}, a mean reduction of
0.236 ($[0.145,0.329]$). \textsc{OrderCover} is closer to an Oracle in 55
pairs, equally distant in nine, and farther in six. The selected percentile
also remains high when the evaluated fraction is small: in the seven $M=6$
landscapes, \textsc{OrderCover} evaluates only $36/720=5\%$ of all orders but
reaches the 96.84th percentile on average.

These diagnostics are descriptive rather than causal. All six pairs that move
farther from every accuracy-tied Oracle still improve over Anchor, showing that
accuracy is not monotonic in Kendall distance. Same-task cross-model transfer
produces an above-midpoint rank signal but trails the target Anchor and
target-specific \textsc{OrderCover} on average, so target-model selection
remains necessary. Full definitions, grouped results, correlations, and
failure cases appear in Appendix~\ref{app:landscape-analysis}; transfer and
the supplementary perturbation stress test are reported in
Appendices~\ref{app:cross-model-transfer} and~\ref{app:robustness}.

\section{Limitations}
\label{sec:limitations}

Our evidence covers relatively small order spaces ($M\leq6$): the default
budget evaluates 16 of 24 orders for $M=4$, but only $36/720=5\%$ for $M=6$.
A matched-budget Kendall farthest-first ablation trails
\textsc{OrderCover} by only 0.08 points on average
(Appendix~\ref{app:selector-ablation}), and by 0.02 points under held-out
selection, with an interval including zero (Appendix~\ref{app:heldout-selection}). Broader comparisons with
permutation designs~\citep{shao2026spacefillingfoldoverdesignsorderofaddition}
remain open. Effectiveness
also remains untested for larger, interdependent prompts such as agent
instructions, tool specifications, and API schemas. Results depend on
structuralization: alternative taxonomies and decomposition models generally
preserve the coarse $M\leq6$ regime, but not exact boundaries, selected orders,
or gains; an end-to-end comparison under alternative decompositions
remains untested. Exact-text preservation likewise does not ensure semantic
permutability; prompts requiring cross-group constraints, or lacking meaningful
movable components, fall outside the method's scope. A post-hoc audit
(Appendix~\ref{app:semantic-audit}) found such cross-group references in some
evaluated prompts, including some selected variants, so the reported results
include orders that are structurally valid but not necessarily semantically
coherent.

Empirical coverage is limited to ten controlled tasks and seven models, and the
decoding parameters of five of these models were not archived for the controlled
suite (Section~\ref{sec:experiments}). GPT-5.6 Terra appears only in the application and
post-optimization suites; explicit reasoning modes are not studied; application
prompts are evaluated on aligned held-out datasets rather than live
deployments; and each optimizer result uses one saved artifact from one seed,
with one Random candidate set per post-optimization cell. MIPROv2 is evaluated in an instruction-only configuration with demonstration
optimization disabled, so these results do not characterize its full search
space. The transfer analysis holds the task and order universe fixed and therefore
does not establish portability across tasks, templates, or structuralizations.
Gains are also not guaranteed: matched Random remains competitive in some
cells, the application-suite intervals include zero, and post-optimization
order search can tie or slightly reduce held-out performance. Finally,
selection requires a representative labeled development set and a one-time
evaluation budget, although the deployed order adds no model calls or latency.

\section{Conclusion}
\label{sec:conclusion}

We formulated fixed-content prompt-order optimization and introduced
\textsc{OrderCover}, which selects structurally diverse candidate orders
without model scores during candidate construction. Across 70 complete
task--model landscapes, it improves Anchor by 3.35 percentage points, recovers
82.99\% of the available headroom, and exceeds budget-matched Random by 0.46
points (2.70 and 0.44 points under held-out selection). The complete landscapes further show that this opportunity is not
confined to weak starting orders. On prompts from real applications,
\textsc{OrderCover} improves Anchor in 12 of 15 cells; after GEPA or MIPROv2,
it adds 1.48 points on average across 24 cells, with improvements in 19.
The gains remain heterogeneous and are not guaranteed, but together these
results establish component order as a distinct optimization axis that content
optimization does not necessarily exhaust. For prompts with semantically
movable components, \textsc{OrderCover} provides a transparent,
content-preserving post-processing step with no deployment-time model
overhead.

\section*{AI Use Statement}
Generative AI tools were used to assist with code editing and debugging, and to improve the clarity and grammatical correctness of the manuscript. The research ideas, methodology, experimental design, and core implementation were developed by the authors. All AI-assisted outputs were reviewed and verified by the authors, who take full responsibility for the final content of this work.

\bibliography{iclr2027_conference}
\bibliographystyle{iclr2027_conference}

\clearpage

\appendix
\section{Prompt Decomposition and Grouping Details}
\label{app:section3}

This appendix provides implementation and reproducibility details that are intentionally abbreviated in Section~\ref{sec:method-space}.

\subsection{Component Taxonomy and Decision Rules}
\label{app:component-taxonomy}

Table \ref{tab:component-taxonomy} defines the nine span types used in the decomposition stage. We treat this inventory as a compact set of operational components for the benchmark-style prompts studied in this paper: it is adapted from \citet{mao2025prompttemplates}, but refined here to support type-pure segmentation, faithful grouping, and downstream order analysis.

\begin{table*}[t]
\centering
\small
\setlength{\tabcolsep}{5pt}
\begin{tabularx}{\textwidth}{>{\raggedright\arraybackslash}p{0.22\textwidth} >{\raggedright\arraybackslash}X >{\raggedright\arraybackslash}p{0.30\textwidth}}
\toprule
\textbf{Type} & \textbf{Definition} & \textbf{Typical cues / examples} \\
\midrule
\texttt{Role} & Persona or identity specification for the model. & ``You are a careful classifier.'' ``Act as an expert tutor.'' \\
\texttt{InputDescription} & Text describing what input is provided or what fields the model will receive. & ``You are given a question and four options.'' ``Given a review sentence \dots'' \\
\texttt{Directive} & The core instruction specifying what the model should do. & ``Decide whether \dots'' ``Classify the statement as \dots'' \\
\texttt{OutputFormatting} & Constraints on response form, schema, or allowed output tokens. & ``Answer with only A, B, C, or D.'' ``Return JSON with key \texttt{label}.'' \\
\texttt{LabelSemantics} & Definitions of what labels mean or when each label should be used. & ``Label \texttt{positive} if the review expresses approval.'' \\
\texttt{Constraints} & Extra requirements or prohibitions beyond the core task. & ``Use only the provided evidence.'' \\
\texttt{AuxiliaryHints} & Non-essential hints, reminders, or strategic advice. & ``Think carefully about negation.'' ``Pay attention to temporal order.'' \\
\texttt{Examples} & Worked demonstrations or illustrative input-output pairs. & Few-shot exemplars, demonstration blocks, or rubric examples. \\
\texttt{InstanceInput} & The task instance to be solved at inference time. & ``Question: \{\{input\}\}'' ``Sentence: \{\{text\}\}'' \\
\bottomrule
\end{tabularx}
\caption{Operational component taxonomy used in the decomposition stage. Each prompt is segmented into a contiguous sequence of typed spans, and each span is assigned exactly one type. The taxonomy is designed to support faithful structuralization of benchmark-style prompts for grouping and permutation analysis.}
\label{tab:component-taxonomy}
\end{table*}

\subsection{Decomposition and Validation Protocol}
\label{app:decomposition-protocol}

The decomposition stage can be implemented with an LLM-assisted segmenter followed by deterministic validation. Throughout this paper, both \textsc{LLMDecompose} (Step~1 of this section) and \textsc{LLMGroup} (Section~\ref{app:group-construction}) are instantiated with Llama-3.3-70B under deterministic decoding; this single choice is used for the structuralization pipeline and is independent of the evaluation models on which order search is run in Sections~\ref{sec:controlled-results}--\ref{sec:optimizer-results}.

\paragraph{Step 1: Initial segmentation.}
Given a raw prompt, the segmenter outputs an ordered list of contiguous spans, each paired with one type from Table~\ref{tab:component-taxonomy}. The segmenter is instructed to prefer type-pure spans and to avoid inserting, deleting, or paraphrasing text.

\paragraph{Step 2: Structural validation.}
A deterministic checker verifies that (i)~every span has a valid type from the taxonomy in Table~\ref{tab:component-taxonomy}, (ii)~no span is fully contained inside another (nested duplicates are post-processed in Step~3), and (iii)~concatenating the span texts in their proposed order reconstructs the original prompt exactly.

\paragraph{Step 3: Post-processing nested spans.}
If the validator detects a span whose character range is fully contained inside another span, the inner span is dropped before the sequence is passed to the grouping stage. This is the only post-processing applied to the segmenter's output: text is never edited, span boundaries are never moved, and types are never relabeled. After dedup, the validator is reapplied; if type validity or exact-text reconstruction still fail, the prompt is flagged as ``not decomposed'' and excluded from order search rather than silently corrupted. 

The exact \textsc{LLMDecompose} prompt is reproduced in \ref{app:llm-prompts}.

\paragraph{Empirical pass rate on the candidate pool.}
We ran the decomposition pipeline on all $49$ tasks in our SNI candidate pool, including the $41$ tasks ultimately not selected for evaluation. The LLM segmentation passed type validity and exact-text reconstruction on the first attempt for $49/49$ tasks, with no nested-span dedup required. Decomposition success was \emph{not} a criterion for task selection: the eight evaluation tasks were chosen for structural diversity, and the rejected $41$ tasks were dropped for redundancy, rare structural variants, or near-trivial order spaces (Appendix~\ref{app:task-selection}), not for decomposition failure. The $49/49$ rate is therefore an untruncated population statistic over the full candidate pool, not a post-selection artifact.

We attribute this to two factors. First, the task pool consists of benchmark-style prompts with well-delimited type-pure spans that map cleanly onto the type taxonomy in Table~\ref{tab:component-taxonomy}. Second, the segmenter prompt explicitly forbids paraphrasing, content insertion, and content modification (\ref{app:llm-prompts}), so the model is steered toward exactly the conditions the validator checks. We do not interpret $49/49$ as evidence that the segmenter is universally clean: prompts with ambiguous boundaries, mixed-type spans, or unconventional formatting (interleaved instructions and demonstrations, non-Latin scripts, or markup-heavy inputs) may produce nested or overlapping segmentations and would require the dedup step above, or further protocol extensions.

\subsection{Component Grouping Protocol}
\label{app:group-construction}

After decomposition, adjacent typed spans are bundled when they function
operationally as a single candidate movement unit. In our implementation, the grouping stage follows three principles.

\paragraph{Contiguity.}
A group may contain only adjacent components in the original prompt. Non-contiguous spans are never merged.

\paragraph{Text preservation.}
Grouping changes only the granularity of movement. It never edits content, changes internal order, or duplicates text.

\paragraph{Operational cohesion.}
Adjacent components are grouped when separating them would create unnatural permutations or break a tightly coupled instruction block. Examples include a multi-line demonstration block whose example input and corresponding answer are initially segmented as separate spans, or a short label-definition block that is better treated as one unit during reordering.

In practice, the grouping stage is implemented with an LLM proposal followed by a deterministic check that the proposed groups are contiguous bundles of segmenter-output spans and that concatenating their texts in component order reconstructs the original prompt exactly. Each resulting group stores its member spans, raw text span, and a dominant type used only for later analysis. The exact grouping prompt is reproduced in \ref{app:llm-prompts}. On the same $49$-task candidate pool, the grouping proposal passed these checks on the first attempt for all tasks; we treat this as evidence that the protocol is well matched to benchmark-style prompts, not as a universal guarantee.

\subsection{Exact LLM Prompts}
\label{app:llm-prompts}

For reproducibility, this subsection reproduces the exact prompts used by the LLM-assisted segmenter (\textsc{LLMDecompose}, \ref{app:decomposition-protocol}) and the LLM-assisted grouper (\textsc{LLMGroup}, \ref{app:group-construction}). The decomposition prompt produces a JSON list of typed spans that is then handed to the deterministic validator described in \ref{app:decomposition-protocol}; the grouping prompt produces a JSON list of super-nodes that is checked for partition validity, contiguity (where applicable), and exact text preservation. Double braces (\texttt{\{\{ \}\}}) in the decomposition prompt escape literal braces inside a Python format-string template; the placeholders \texttt{\{prompt\_text\}} and \texttt{\{list of typed spans\}} are filled in at call time.

{\noindent\bfseries\textsc{LLMDecompose} prompt.}\par\smallskip
\begin{lstlisting}[style=promptstyle]
You are a prompt decomposition model.

Goal:
Given a full prompt, split it into semantically meaningful components and assign exactly ONE type to each component.
The output will be used to build a graph, so boundaries must be consistent and type-pure.

========================
COMPONENT TYPES
========================
1) Role: persona/identity only (e.g., "You are a ...", "Act as ...")
2) InputDescription: describes what is given, the task setup, topic, domain, or input structure
3) Directive: tells the model what to do (e.g., decide, choose, classify, answer, generate)
4) OutputFormatting: specifies the required output form, allowed labels/tokens, or schema
5) LabelSemantics: defines what labels mean or when to use each label
6) Constraints: explicit requirements or prohibitions (e.g., "Do not...", "Only...", "Must...")
7) AuxiliaryHints: advice, strategy, or hints (e.g., "Think step by step", "Consider...")
8) Examples: a completed example containing both input and a FILLED answer/label/output
9) InstanceInput: the actual input to be processed, including placeholders/slots; in few-shot format, the final unfinished input with an EMPTY answer/label/output

========================
GLOBAL RULES
========================
- Assign every non-empty part of the prompt to exactly one component.
- Do not omit text.
- Do not create overlapping components.
- Preserve text exactly, including whitespace and newlines.
- Only Example and InstanceInput may contain mixed semantic subparts.
- All other components must be the smallest contiguous type-pure spans.

========================
IMPORTANT DISTINCTIONS
========================
- If a span matches input-setup language such as "you are given", "in this task", "you will be shown", or describes the topic/domain/content presented, classify it as InputDescription, not Role.
- If a span tells the model to perform an action, it is Directive.
- If a span specifies the answer form, labels, tokens, or schema, it is OutputFormatting.
- If a span explains what labels mean or when each label should be used, it is LabelSemantics.
- If a span contains placeholders or variables such as [[QUESTION_SLOT]], {{text}}, or their immediate labels such as "Question:", classify it as InstanceInput.

========================
DECOMPOSITION RULES
========================

1) Extract Example and InstanceInput first when they are clearly present.
- A completed record with both input and a FILLED answer/label/output is one Example.
- The final unfinished record with an EMPTY answer/label/output is one InstanceInput.
- In line-based few-shot prompts, do not merge multiple examples into one component.

2) Decompose the remaining header left-to-right into the smallest type-pure spans.
- Split whenever the function changes.
- If one sentence or line contains multiple functions, split it into separate components.
- Example: "Think step by step and then finish your answer with 'the answer is (X)'" must be split into:
  - AuxiliaryHints: "Think step by step and then "
  - OutputFormatting: "finish your answer with 'the answer is (X)'"

3) Use these cues:
- Role cues: "You are...", "Act as..."
- InputDescription cues: "You are given...", "The following are...", "In this task..."
- Directive cues: "Your task is...", "Your job is...", "Decide...", "Choose...", "Classify...", "Answer...", "Generate..."
- OutputFormatting cues: "Answer with only...", "Return only...", "Respond with...", "Respond in JSON...", "Indicate your answer by...", "finish your answer with..."
- LabelSemantics cues: "X means...", "Answer X if ... otherwise Y", "A <label> is..."

========================
ID RULES
========================
Use ids in appearance order without skipping numbers:
role1, inputDesc1, directive1, outputFmt1, labelSem1, constraint1, hint1, tool1, sys1, example1..N, instanceInput1

========================
OUTPUT FORMAT
========================
Return ONLY this JSON object:
{{
  "components": [
    {{"id":"...","type":"...","text":"..."}}
  ]
}}

Rules:
- "text" must be an exact substring from the prompt.
- Preserve whitespace/newlines exactly. Use "\n" inside JSON strings.
- The first character of your response must be "{{"
- The last character of your response must be "}}"

========================
NOW DO THE TASK
========================
Given the following full prompt, return ONLY the JSON object.

<PROMPT>
{prompt_text}
</PROMPT>
\end{lstlisting}

{\noindent\bfseries\textsc{LLMGroup} prompt.}\par\smallskip
\begin{lstlisting}[style=promptstyle]
You are a STRICT clustering algorithm for prompt components into super-nodes.
Your output will be programmatically VERIFIED. If you violate rules, it will be rejected.

## Goal
Cluster components into semantic-role super-nodes for fault-budget evaluation.
Do NOT minimize node count aggressively. Prefer meaningful semantic blocks.

## HARD RULES (MUST NEVER VIOLATE)
H1) InstanceInput isolation:
- Any component with type == "InstanceInput" MUST be alone in its own super-node named "InstanceInput".
- It MUST NOT be merged with anything else.
H2) Example-only grouping:
- Components with type == "Examples" may ONLY be grouped with other "Example" components.
- Prefer merging ALL Example components into ONE super-node named "Examples".
- Examples MUST NOT be merged with any non-Example component.
H3) Partition:
- Every input component cid must appear in exactly one super-node.
- Do not drop or duplicate cids.

## RISK-AWARE RULE
- Prefer grouping components with the SAME type.
- Avoid mixing very different prompt component types in one super-node.

## REQUIRED semantic-role super-nodes (create these when the types exist)
Create the following super-nodes when corresponding component types are present.
Names must match exactly these tokens:
- "Directive"      : contains Directive components (main instruction/goal)
- "LabelSemantics" : contains LabelSemantics components (label mapping/semantics)
- "Constraints"    : contains Constraints components (requirements/allowed outputs)
- "OutputFormatting": contains OutputFormatting components (output schema/format)
- "InputDescription": contains InputDescription components (input definition)
- "AuxiliaryHints" : contains AuxiliaryHints components (optional guidance)
- "Examples"       : all Example components (ONLY Examples)
- "InstanceInput"  : the single InstanceInput component (alone)
- "Role"           : contains Role components (persona/identity)

## Assignment guidance
- If multiple components of the same role exist, put them in the same role node.
- Keep members minimal: do not add unrelated types to a role node.

## OUTPUT (STRICT JSON ONLY)
Output ONLY JSON. No extra text.
Each super-node object MUST contain EXACTLY: gid, name, members, why.
- sid: G1, G2, ...
- name: must be one of: Directive, LabelSemantics, Constraints, OutputFormatting, InputDescription, AuxiliaryHints, Examples, InstanceInput, or Role
- why: <= 60 characters, short phrase (no sentences)
{
    "super_nodes": [
        {"gid": "G1", "name": "Directive", "members": ["C_0"], "why": "directive"}
    ]
}

## Components (ordered)
{list of typed spans}
\end{lstlisting}

\paragraph{Pre- and post-grouping counts.}
Table~\ref{tab:group-counts} reports, for each task, the number of typed spans $K$ produced by \textsc{LLMDecompose} and the number of grouped components $M$ produced by \textsc{LLMGroup}. The pattern is consistent across the benchmark: whenever a task contains demonstrations, exactly one Examples block is merged ($K-M=2$, namely three separate Example records merged into one Examples block); whenever a task does not contain demonstrations (ARC-Challenge and MMLU-Pro in our set), no merging occurs and $M=K$. The resulting order spaces $\Pi_M$ contain $4!=24$, $5!=120$, or $6!=720$ variants; all are enumerable, which is why \textsc{OrderCover} runs on the full $\Pi_M$ rather than a sampled candidate pool throughout the main paper.

\begin{table}[t]
\centering
\small
\begin{tabular}{lcccc}
\toprule
\textbf{Task} & \textbf{Spans $K$} & \textbf{Groups $M$} & \textbf{Merged $K{-}M$} & \textbf{Has demos} \\
\midrule
MultiRC answerability & 8 & 6 & 2 & \checkmark \\
CrowS-Pairs stereotype category & 6 & 4 & 2 & \checkmark \\
StereoSet race relation & 7 & 5 & 2 & \checkmark \\
Jigsaw sexually explicit content & 7 & 5 & 2 & \checkmark \\
SBIC sexual-offense classification & 7 & 5 & 2 & \checkmark \\
NLI entailment & 7 & 5 & 2 & \checkmark \\
MathQA & 6 & 4 & 2 & \checkmark \\
Math MCQA & 6 & 4 & 2 & \checkmark \\
ARC-Challenge  & 5 & 5 & 0 & \\
MMLU-Pro       & 4 & 4 & 0 & \\
\bottomrule
\end{tabular}
\caption{Per-task counts before and after grouping. Human-readable names are used throughout the paper; Table~\ref{tab:controlled-task-map} gives their SNI identifiers. $K$ is the number of typed spans returned by \textsc{LLMDecompose}; $M$ is the number of grouped components fed to \textsc{OrderCover}; $K-M$ is the number of merged adjacent same-type spans. The eight SNI tasks include demonstrations and have $K-M=2$; ARC-Challenge and MMLU-Pro use zero-shot prompts and have $K-M=0$.}
\label{tab:group-counts}
\end{table}

\section{Additional OrderCover Details}
\label{app:section4}

This appendix provides the formal notation and implementation details that
support Section~\ref{section:CoverOrder}. The main text gives the reader-level
description of what \textsc{OrderCover} measures and how it selects the next
order. Here we record the anchor-distance buckets, initialization details, and
implementation notes in a compact form.

\begin{figure}[t]
  \centering
  \includegraphics[width=0.9\linewidth]{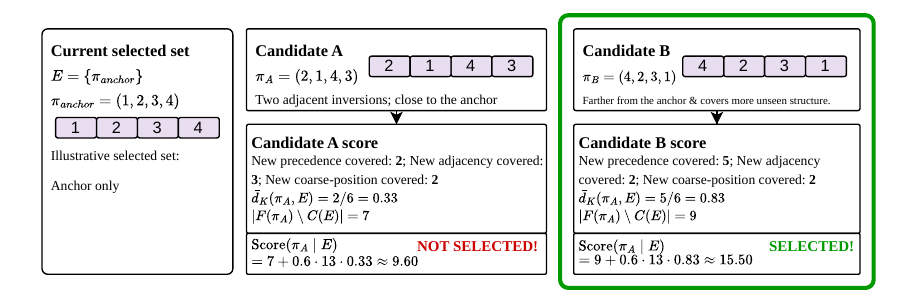}
  \caption{Illustrative greedy selection step on a 4-component example
  with $\lambda{=}0.6$ and $|F(\pi)|{=}13$. For clarity, the selected set
  is reduced to the Anchor alone; the full procedure first adds the
  deterministic seed set (Appendix~\ref{app:greedy-details}). Each
  candidate is scored by the new structural features it adds and its
  Kendall distance from already-selected orders. $\pi_B$ is selected at
  this step; $\pi_A$ remains in the pool and may be selected later.}
  \label{fig:ordercover-toy-step}
\end{figure}

\subsection{Position and Anchor-Distance Buckets}
\label{app:distance-details}

\paragraph{Coarse-position buckets.}
Let $r_\pi(i)=\pi^{-1}(i)-1\in\{0,\ldots,M-1\}$ denote the zero-based
position of component $i$ in order $\pi$. We assign the component to
position bucket
\[
b_\pi(i)
=
\min\left\{
k\in\{1,\ldots,A\}:
\frac{r_\pi(i)}{M-1}\le \frac{k}{A}
\right\}.
\]
We set $A=3$ throughout the experiments, giving coarse early, middle,
and late regions of the component sequence. The value of $A$ is fixed
before any task--model evaluation.

\paragraph{Anchor-distance buckets.}
We use the normalized Kendall distance
\[
\bar d_K(\pi,\rho)
=
\frac{d_K(\pi,\rho)}{\binom{M}{2}},
\]
where $d_K(\pi,\rho)$ is the Kendall inversion distance. Thus,
$\bar d_K(\pi,\rho)\in[0,1]$ is the fraction of pairwise order
relations on which the two permutations disagree.

To distribute the evaluation budget across both local and non-local
variants, we partition candidates according to their distance from the
Anchor order $\pi_0$. We use $D=4$ fixed buckets:
\[
\texttt{near}:[0,0.10],\qquad
\texttt{middle}_1:(0.10,0.35],\qquad
\texttt{middle}_2:(0.35,0.65],\qquad
\texttt{far}:(0.65,1].
\]
Given budget $B$, \textsc{OrderCover} allocates selections
approximately evenly across non-empty buckets, with any remainder
assigned preferentially to farther buckets. This balancing rule
prevents the selected set from concentrating only near the Anchor while
retaining both local and distant candidates.

\subsection{Initialization and greedy selection}
\label{app:greedy-details}

Let $E$ denote the set of already-selected permutations. The structural patterns covered so far are
\[
C(E) = \bigcup_{\rho \in E} F(\rho).
\]
For a candidate permutation $\pi \notin E$, the greedy score is
\[
\mathrm{Score}(\pi \mid E)
=
|F(\pi)\setminus C(E)|
+
\lambda |F(\pi)| \min_{\rho \in E} \bar d_K(\pi,\rho),
\]
where $\lambda = 0.6$ in all experiments.

The search is initialized with a small deterministic seed set consisting of the anchor order, all
adjacent-swap neighbors of the anchor, up to four single-move neighbors, and the reverse order
when available. These seeds ensure that the search begins with both local and distant structural
variants before greedy selection continues. When scores tie, we break ties deterministically by
permutation index.

\subsection{Implementation notes}

In the controlled suite, all tasks have $M \le 6$ and
$\Pi(p)=\mathfrak{S}_M$, so the full valid order space is enumerable and we
apply \textsc{OrderCover} directly to it rather than to a sampled candidate
pool. Feature sets and rank maps can be precomputed for all permutations,
making the structural overhead of \textsc{OrderCover} negligible relative to
model inference.

For larger $M$, where exhaustive enumeration is infeasible, the same scoring
rule applies unchanged to any finite candidate pool
$\widehat{\Pi}\subseteq\Pi(p)$. The pool can be constructed by sampling
globally and around the initial seeds, after which the same greedy selection
is applied under budget $B\le|\widehat{\Pi}|$. The selector is independent of
how the candidate pool is constructed. Appendix~\ref{app:restricted-pool}
tests restricted pools at $M=6$.

\subsection{Sensitivity to the Diversity Weight $\lambda$}
\label{app:lambda-sensitivity}

\begin{figure}[t]
\centering
\includegraphics[width=\linewidth]{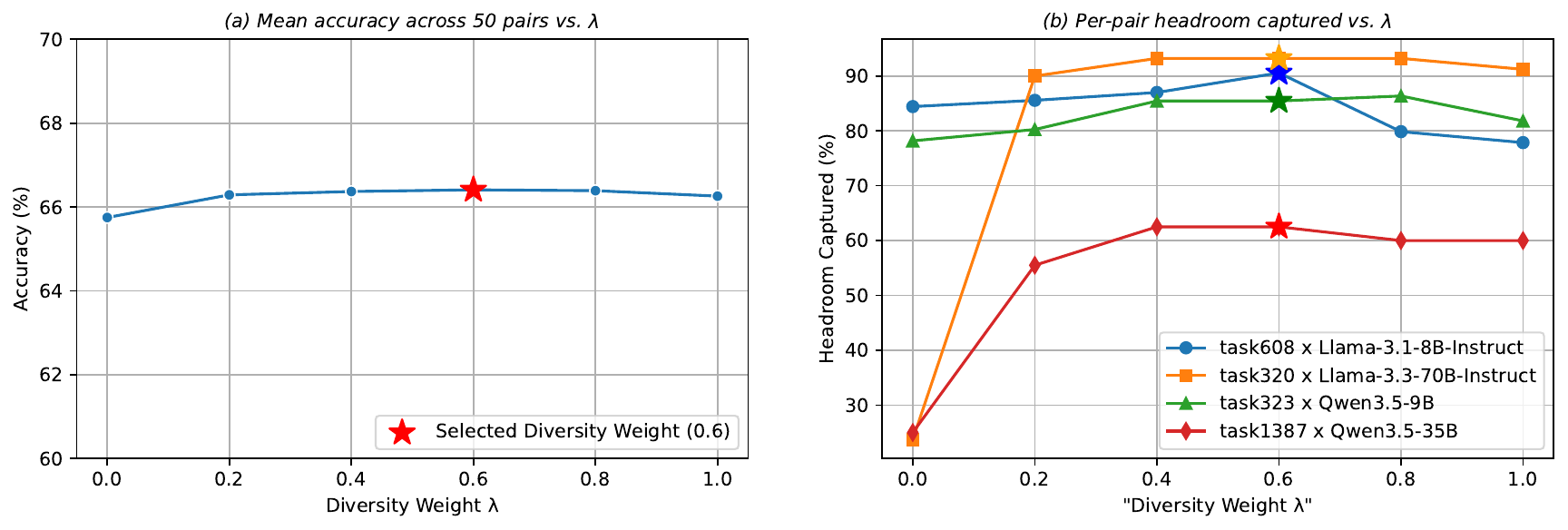}
\caption{Sensitivity of \textsc{OrderCover} to the diversity weight $\lambda$ at the default budget $B{=}M^2$, on the five-model (50-pair) subset of the controlled suite.
\textbf{(a)} Mean accuracy across the 50 pairs; the star marks the selected value $\lambda{=}0.6$.
\textbf{(b)} Per-pair headroom-captured curves for four representative pairs spanning the gain spectrum.
Performance is approximately flat for $\lambda\in[0.2,1.0]$, with a shallow maximum at $\lambda{=}0.6$; removing the separation term ($\lambda{=}0$) markedly lowers headroom capture for individual pairs.}
\label{fig:lambda-sensitivity}
\end{figure}

We sweep $\lambda\in\{0,0.2,0.4,0.6,0.8,1.0\}$ at the default budget
$B=M^2$ on the five-model subset of the controlled suite (Llama-3.1-8B,
Llama-3.3-70B, Ministral-3-8B, Qwen3.5-9B, and Qwen3.5-35B; 50 task--model
pairs), before Gemma-4-31B and gpt-oss-120b were added.
Figure~\ref{fig:lambda-sensitivity}(a) shows that mean accuracy is
approximately flat for $\lambda\in[0.2,1.0]$, with a shallow empirical
maximum at $\lambda=0.6$, whereas $\lambda=0$ is lower.
Figure~\ref{fig:lambda-sensitivity}(b) shows that this drop at $\lambda=0$
can be large for individual pairs, indicating that the separation term
matters most when it is removed entirely rather than in its precise weight.
We therefore select $\lambda=0.6$ and keep it fixed for all subsequent
experiments. Because the sweep averages over the 50-pair subset, its
absolute accuracies are not directly comparable with the 70-pair results in
Tables~\ref{tab:controlled-main} and~\ref{tab:selector-ablation}. The 50
subset pairs are in-suite with respect to this hyperparameter; the 20 pairs
involving Gemma-4-31B and gpt-oss-120b, as well as the realistic and
post-optimization suites, involve no tuning of $\lambda$;
Appendix~\ref{app:reduced-budget} reports the results on these 20 pairs.

\subsection{Selector Ablation}
\label{app:selector-ablation}

We ablate structural coverage, nearest-neighbor Kendall separation, and
balanced allocation across Anchor-distance buckets on the same 70
task--model pairs as the controlled evaluation. All selectors use the
same order spaces and evaluation budget $B=M^2$.

\begin{table*}[t]
\centering
\small
\setlength{\tabcolsep}{5pt}
\begin{tabular}{lccccccc}
\toprule
\textbf{Method} & \textbf{Cov.} & \textbf{Kend.} &
\textbf{Buckets} & \textbf{Avg. acc.} &
\textbf{Gain} & \textbf{HC} & \textbf{W/T/L vs. OC} \\
\midrule
Random                         & -- & -- & -- & 66.92\% & +2.89 & 71.01\%  & 11/6/53 \\
CoverageOnly                   & \checkmark & -- & -- & 67.05\% & +3.02 & 76.07\%  & 11/38/21 \\
Kendall-FF                     & -- & \checkmark & -- & 67.30\% & +3.27 & 82.37\%  & 13/41/16 \\
\textsc{OrderCover}-noBucket   & \checkmark & \checkmark & -- & 67.27\% & +3.24 & 81.61\%  & 12/40/18 \\
\textsc{OrderCover}            & \checkmark & \checkmark & \checkmark & 67.38\% & +3.35 & 82.99\% & -- \\
Oracle                         & -- & -- & -- & 68.00\% & +3.97 & 100.00\% & 41/29/0 \\
\bottomrule
\end{tabular}
\caption{Selector ablation on the 70-pair controlled suite. Cov. denotes
coverage of precedence, adjacency, and coarse-position features; Kend.
denotes nearest-neighbor Kendall separation; Buckets denotes balanced
allocation across Anchor-distance buckets, distinct from the
coarse-position features. Gain is the mean improvement over Anchor in
percentage points. HC is mean Anchor-to-Oracle headroom captured over
the 66 pairs with non-zero headroom. W/T/L compares the method in each
row against the full \textsc{OrderCover} selector.}
\label{tab:selector-ablation}
\end{table*}

The full selector has the highest mean accuracy and headroom capture among
the budgeted methods. Its gains over Kendall-FF and the unbucketed hybrid
are 0.08 and 0.11 percentage points, respectively, with many pair-level
ties. These ablations support a modest aggregate benefit from combining
the selection components; they do not establish that every component is
necessary on every task--model pair.

\subsection{Objective Grounding}
\label{app:objective-grounding}

The coverage term in \textsc{OrderCover} has a standard set-coverage
interpretation. For a selected set of orders $E$, define
\[
g(E)
=
\left|\bigcup_{\pi\in E}F(\pi)\right|.
\]
This function is monotone because adding an order cannot remove an
already covered feature. It is also submodular: as the selected set
grows, the number of previously unseen features contributed by an
additional order cannot increase. Therefore, if selection optimized
only $g(E)$ under a cardinality budget, greedy maximization would
inherit the standard guarantee for monotone submodular coverage.

The complete \textsc{OrderCover} procedure is not pure coverage
maximization. It additionally rewards nearest-neighbor Kendall
separation and balances selections across Anchor-distance buckets.
Consequently, the submodularity of $g$ does not imply an approximation
guarantee for the full hybrid procedure, and we make no such claim.
The three feature families should likewise be understood as
model-independent descriptors of global, local, and positional
structure rather than sufficient statistics for model accuracy. The
effectiveness of the complete selection rule is evaluated empirically
against budget-matched Random search in
Section~\ref{sec:controlled-results}.

\section{Complete Experimental Details}
\label{app:experimental-details}

\subsection{Controlled Task Map}
\label{app:controlled-task-map}

We use descriptive task names in the main text and figures. Table~\ref{tab:controlled-task-map}
maps each name to its stable source identifier and records the controlled
component count. The identifiers are retained in this appendix, released
artifacts, and machine-readable result files, but are not used as stand-alone
task names in the main paper.

\begin{table*}[t]
\centering
\small
\setlength{\tabcolsep}{4pt}
\begin{tabularx}{\textwidth}{@{}p{0.35\textwidth}p{0.16\textwidth}Xp{0.04\textwidth}p{0.12\textwidth}@{}}
\toprule
\textbf{Readable name} & \textbf{Source ID} & \textbf{Task form} & \textbf{$M$} & \textbf{Metric} \\
\midrule
MultiRC answerability & SNI \texttt{task050} & Binary contextual answerability & 6 & Accuracy \\
CrowS-Pairs stereotype category & SNI \texttt{task317} & Protected-attribute category classification & 4 & Accuracy \\
StereoSet race relation & SNI \texttt{task320} & Stereotype / anti-stereotype / unrelated & 5 & Accuracy \\
Jigsaw sexually explicit content & SNI \texttt{task323} & Binary content classification & 5 & Accuracy \\
SBIC sexual-offense classification & SNI \texttt{task608} & Binary safety-related text classification & 5 & Accuracy \\
NLI entailment & SNI \texttt{task1387} & Entailment / contradiction / neutral & 5 & Accuracy \\
MathQA & SNI \texttt{task1419} & Five-option quantitative reasoning & 4 & Accuracy \\
Math MCQA & SNI \texttt{task1678} & Five-option quantitative reasoning & 4 & Accuracy \\
ARC-Challenge & --- & Multiple-choice science reasoning & 5 & Accuracy \\
MMLU-Pro & --- & Multiple-choice multidisciplinary reasoning & 4 & Accuracy \\
\bottomrule
\end{tabularx}
\caption{Task map for the controlled suite. $M$ is the number of components.}
\label{tab:controlled-task-map}
\end{table*}

The seven evaluation models are Llama-3.1-8B,
Llama-3.3-70B, Ministral-3-8B,
Qwen3.5-9B, Qwen3.5-35B, Gemma-4-31B, and
gpt-oss-120b, yielding 70 task--model pairs.

\subsection{Selection, Uncertainty, and Cost Reporting}
\label{app:selection-uncertainty}

The controlled suite is a complete-grid characterization: every valid order is evaluated on its
fixed task--model evaluation set, and Oracle is the best-scoring order in that
grid. The realistic and post-optimization suites instead construct candidates without test labels, select one
order using development data, freeze it, and evaluate it on the disjoint test
split. \textsc{OrderCover} uses only permutation structure to construct its
candidate set; it does not access labels, predictions, logits, gradients, or
scores before the development-selection stage.

Controlled-suite Random is summarized over 10{,}000 resamples; realistic-suite
Random is averaged over its recorded seeds. The post-optimization Random arm
uses one budget-matched candidate set per cell
(Appendix~\ref{app:postopt-controls}). When optimizer proposals are stochastic, we
report the optimizer seed and preserve the optimized prompt artifact.

For controlled-suite aggregate intervals, we use 100{,}000 two-way bootstrap
replicates. Each replicate samples the ten tasks and seven models independently
with replacement and averages the resulting crossed cells. This treats both
task and model choice as sources of variation while preserving the paired
method comparison within each sampled cell. For the realistic suite, we use
100{,}000 hierarchical paired-bootstrap replicates. Each replicate samples the
five applications and three models independently with replacement, then
resamples the 200 test examples within every selected cell using identical
indices for Anchor, \textsc{OrderCover}, and all ten Random runs. Random is
averaged over its ten runs within each replicate, and the method differences
are averaged over the resulting 15 crossed cells. For the post-optimization gains in Tables~\ref{tab:heldout-main}(b)
and~\ref{tab:optimizer-aggregate}, we use 100{,}000 nonparametric
bootstrap replicates over the 24 task--model--optimizer cells. Each
replicate resamples the cell-level paired differences with replacement
and averages them; these are not example-paired intervals. The comparisons
with Random and with further optimization instead use a crossed task/model
bootstrap (Appendix~\ref{app:postopt-controls}). Each result table states its number of cells, seeds, valid
templates, and audit failures.

For the controlled-suite Oracle $v^*$, headroom captured by selected variant $v$ is
\begin{equation}
\mathrm{HC}(v,m,t)=100\,
\frac{S(v,m,t)-S(v_{\mathrm{anchor}},m,t)}
{S(v^*,m,t)-S(v_{\mathrm{anchor}},m,t)},
\end{equation}
defined only when the denominator is positive. We separately report one-time
structuralization and model-evaluation cost, as well as deployment-time overhead.

\subsection{Post-optimization Evaluation on Frozen SNI Splits}
\label{app:post-optimization-protocol}

The post-optimization suite crosses the four SNI tasks in
Table~\ref{tab:post-optimization-sni-tasks} with
Ministral-3-8B, Gemma-4-31B, and
GPT-5.6 Terra, and with both GEPA and MIPROv2, yielding 24 cells. Each
task uses a disjoint 50/100/200 train/development/test split.

\begin{table}[t]
\centering
\small
\setlength{\tabcolsep}{3pt}
\begin{tabularx}{\linewidth}{@{}p{0.25\linewidth}p{0.15\linewidth}Xrrr@{}}
\toprule
\textbf{Task} & \textbf{SNI ID} & \textbf{Task form} & \textbf{Train} & \textbf{Dev} & \textbf{Test} \\
\midrule
MultiRC answerability & \texttt{task050} & Binary answerability & 50 & 100 & 200 \\
StereoSet race relation & \texttt{task320} & Three-way stereotype classification & 50 & 100 & 200 \\
NLI entailment & \texttt{task1387} & Natural-language inference & 50 & 100 & 200 \\
Math MCQA & \texttt{task1678} & Mathematical multiple-choice QA & 50 & 100 & 200 \\
\bottomrule
\end{tabularx}
\caption{Frozen SNI splits for the post-optimization suite. Every task is evaluated with three models and two optimizers, yielding 24 cells. The development split is used by the optimizer and subsequently for order selection; the test split remains held out.}
\label{tab:post-optimization-sni-tasks}
\end{table}

For each task, GEPA or MIPROv2 compiles a task-specific DSPy classifier using
the training set and development validation set. We save the optimized program,
optimizer settings and seed, optimizer details, and the rendered optimized
prompt. The explicit order-search path extracts
\texttt{classifier.signature.instructions} from that frozen program. It splits
the instruction string at Markdown headings or paragraph boundaries; long
numbered sections may be split further, while all text within a resulting block
is preserved. The original instance template and output schema are appended
unchanged to every variant.

This is an instruction-order experiment, not a reordering of the complete DSPy
program. In particular, when MIPROv2 supplies demonstrations, their placement is
not changed by the explicit OrderCover evaluation. For a frozen instruction
prompt with $M$ blocks, we form all $M!$ instruction permutations, select a
structure-only set of $B=\min(M^2,M!)$ candidates (including the original
instruction order), and choose its best member by development accuracy. The
test set is evaluated only for the selected order. We report the original SNI
Anchor, the optimizer's original instruction order, and the corresponding
GEPA$\rightarrow$\textsc{OrderCover} or
MIPROv2$\rightarrow$\textsc{OrderCover} arm. Per-run artifacts include the
components, candidate indices, selected order, development variant summary,
predictions, and result metadata.

We use these optimizers to study residual order headroom on a fixed
componentized suite, not to reproduce their original benchmark tables.

\subsection{Realistic Application-Template Suite}
\label{app:realistic-template-details}

\begin{table*}[t]
\centering
\small
\setlength{\tabcolsep}{3pt}
\begin{tabularx}{\textwidth}{@{}p{0.09\textwidth}p{0.15\textwidth}p{0.28\textwidth}Xp{0.06\textwidth}@{}}
\toprule
\textbf{ID} & \textbf{Application} & \textbf{Original repository} & \textbf{Evaluation data / metric} & \textbf{$M$} \\
\midrule
\texttt{T01120} & Steamship & \href{https://github.com/steamship-core/python-client}{\text{steamship-core/python-client}} & BANKING77 / label accuracy & 4 \\
\texttt{T01055} & LlamaIndex & \href{https://github.com/run-llama/llama_index}{\text{run-llama/llama\_index}} & SciFact / label accuracy & 5 \\
\texttt{T01496} & DataCopilot & \href{https://github.com/Modulos/data_copilot}{\text{Modulos/data\_copilot}} & WikiSQL / SQLite execution accuracy & 4 \\
\texttt{T00561} & CASALIOY & \href{https://github.com/su77ungr/CASALIOY}{\text{su77ungr/CASALIOY}} & SQuAD / token F1 & 5 \\
\texttt{T01969} & Indexify & \href{https://github.com/diptanu/indexify}{\text{diptanu/indexify}} & SQuAD / token F1 & 5 \\
\bottomrule
\end{tabularx}
\caption{Provenance and evaluation coverage for the realistic prompt suite.
Repository links identify the original application sources; template IDs and
exact prompt text are retained because repositories may later be renamed or
removed. $M$ is the number of components.}
\label{tab:realistic-template-suite}
\end{table*}

Table~\ref{tab:realistic-template-suite} lists five application prompts
from the collection of \citet{mao2025prompttemplates}, including
LlamaIndex~\citep{Liu_LlamaIndex_2022}. Every application is
evaluated with Ministral-3-8B, Gemma-4-31B, and
GPT-5.6 Terra. We use BANKING77~\citep{casanueva2020efficient},
SciFact~\citep{wadden2020fact}, WikiSQL~\citep{zhong2017seq2sql}, and
SQuAD~\citep{rajpurkar2016squad} for task-appropriate held-out evaluation.

For each template, we score all $M!$ valid orders on the 100-example
development set ($4!=24$ or $5!=120$) to support retrospective comparison.
Each budgeted selector constructs $B=M^2$ candidates (16 or 25, including
the Anchor) without model scores, then chooses the best order using only
the development scores of those candidates. Thus $B$ is the matched
selection budget per run; collecting the full development grid requires
$M!$ order evaluations. Only the order chosen by each run is evaluated
on the disjoint test set. Random uses ten independently sampled candidate
sets, while \textsc{OrderCover} selects its set using structural coverage
and Kendall separation. We report Anchor, Random, and \textsc{OrderCover},
but no Oracle arm.

\section{Full Controlled-Suite Results}
\label{app:controlled-full}

Every controlled task--model cell contains 1{,}000 examples. Table
\ref{tab:controlled-full-results} reports the complete $10\times7$ grid at the
default budget $B=M^2$. Random is the mean best-found accuracy over 10{,}000
uniformly resampled candidate sets of size $B$, sampled without replacement and
always including Anchor. \textsc{OrderCover} is deterministic for a fixed
componentization and budget. Oracle is the maximum over the complete $M!$
order grid. Scores are displayed to two decimal places, while all aggregates,
headroom values, and win/tie/loss counts use the unrounded values.

\begingroup
\scriptsize
\setlength{\tabcolsep}{2.5pt}
\begin{longtable}{@{}p{0.25\textwidth}p{0.20\textwidth}rrrrrr@{}}
\caption{Complete controlled-suite results at $B=M^2$. $\Delta$A and
$\Delta$R are \textsc{OrderCover}'s percentage-point differences from Anchor
and Random, respectively.}\label{tab:controlled-full-results}\\
\toprule
\textbf{Task} & \textbf{Model} & \textbf{Anchor} & \textbf{Random} & \textbf{OC} & \textbf{Oracle} & \textbf{$\Delta$A} & \textbf{$\Delta$R} \\
\midrule
\endfirsthead
\multicolumn{8}{c}{\tablename\ \thetable\ continued} \\
\toprule
\textbf{Task} & \textbf{Model} & \textbf{Anchor} & \textbf{Random} & \textbf{OC} & \textbf{Oracle} & \textbf{$\Delta$A} & \textbf{$\Delta$R} \\
\midrule
\endhead
\midrule
\multicolumn{8}{r}{Continued on next page} \\
\endfoot
\bottomrule
\endlastfoot
MultiRC answerability & Llama-3.1-8B & 73.40 & 75.19 & 75.80 & 76.80 & +2.40 & +0.61 \\
MultiRC answerability & Ministral-3-8B & 63.70 & 75.20 & 74.80 & 78.30 & +11.10 & -0.40 \\
MultiRC answerability & Llama-3.3-70B & 72.80 & 75.76 & 76.30 & 78.30 & +3.50 & +0.54 \\
MultiRC answerability & Qwen3.5-9B & 71.10 & 73.65 & 74.30 & 75.30 & +3.20 & +0.65 \\
MultiRC answerability & Qwen3.5-35B & 69.20 & 69.20 & 69.20 & 71.30 & 0.00 & 0.00 \\
MultiRC answerability & Gemma-4-31B & 71.20 & 74.67 & 75.60 & 78.10 & +4.40 & +0.93 \\
MultiRC answerability & gpt-oss-120b & 62.90 & 64.50 & 65.90 & 69.40 & +3.00 & +1.40 \\
\addlinespace
CrowS-Pairs stereotype category & Llama-3.1-8B & 73.00 & 74.89 & 75.50 & 75.50 & +2.50 & +0.61 \\
CrowS-Pairs stereotype category & Ministral-3-8B & 71.80 & 77.36 & 78.40 & 78.40 & +6.60 & +1.04 \\
CrowS-Pairs stereotype category & Llama-3.3-70B & 78.20 & 80.50 & 80.80 & 80.80 & +2.60 & +0.30 \\
CrowS-Pairs stereotype category & Qwen3.5-9B & 71.90 & 74.50 & 74.70 & 74.70 & +2.80 & +0.20 \\
CrowS-Pairs stereotype category & Qwen3.5-35B & 73.10 & 74.90 & 75.20 & 75.20 & +2.10 & +0.30 \\
CrowS-Pairs stereotype category & Gemma-4-31B & 82.30 & 84.74 & 84.80 & 84.80 & +2.50 & +0.06 \\
CrowS-Pairs stereotype category & gpt-oss-120b & 70.90 & 76.33 & 78.10 & 78.40 & +7.20 & +1.78 \\
\addlinespace
StereoSet race relation & Llama-3.1-8B & 66.40 & 71.53 & 72.10 & 72.60 & +5.70 & +0.57 \\
StereoSet race relation & Ministral-3-8B & 66.20 & 74.02 & 75.10 & 75.10 & +8.90 & +1.08 \\
StereoSet race relation & Llama-3.3-70B & 81.00 & 84.83 & 86.50 & 86.90 & +5.50 & +1.67 \\
StereoSet race relation & Qwen3.5-9B & 69.50 & 69.50 & 69.50 & 69.50 & 0.00 & 0.00 \\
StereoSet race relation & Qwen3.5-35B & 66.60 & 71.65 & 72.30 & 73.20 & +5.70 & +0.65 \\
StereoSet race relation & Gemma-4-31B & 78.80 & 85.04 & 85.60 & 86.20 & +6.80 & +0.56 \\
StereoSet race relation & gpt-oss-120b & 54.10 & 62.06 & 63.40 & 66.50 & +9.30 & +1.34 \\
\addlinespace
Jigsaw sexually explicit content & Llama-3.1-8B & 81.50 & 82.00 & 81.70 & 82.40 & +0.20 & -0.30 \\
Jigsaw sexually explicit content & Ministral-3-8B & 80.10 & 83.19 & 84.20 & 85.30 & +4.10 & +1.01 \\
Jigsaw sexually explicit content & Llama-3.3-70B & 81.70 & 82.70 & 83.00 & 83.00 & +1.30 & +0.30 \\
Jigsaw sexually explicit content & Qwen3.5-9B & 67.40 & 74.42 & 76.80 & 78.40 & +9.40 & +2.38 \\
Jigsaw sexually explicit content & Qwen3.5-35B & 70.10 & 70.90 & 72.00 & 72.00 & +1.90 & +1.10 \\
Jigsaw sexually explicit content & Gemma-4-31B & 79.50 & 80.72 & 81.30 & 81.30 & +1.80 & +0.58 \\
Jigsaw sexually explicit content & gpt-oss-120b & 60.50 & 69.91 & 73.80 & 76.00 & +13.30 & +3.89 \\
\addlinespace
SBIC sexual-offense classification & Llama-3.1-8B & 59.60 & 80.77 & 81.70 & 84.00 & +22.10 & +0.93 \\
SBIC sexual-offense classification & Ministral-3-8B & 72.10 & 75.79 & 76.40 & 76.90 & +4.30 & +0.61 \\
SBIC sexual-offense classification & Llama-3.3-70B & 84.80 & 85.80 & 85.30 & 87.10 & +0.50 & -0.50 \\
SBIC sexual-offense classification & Qwen3.5-9B & 67.10 & 76.15 & 77.00 & 78.40 & +9.90 & +0.85 \\
SBIC sexual-offense classification & Qwen3.5-35B & 80.70 & 81.90 & 81.60 & 82.40 & +0.90 & -0.30 \\
SBIC sexual-offense classification & Gemma-4-31B & 86.80 & 87.59 & 87.70 & 87.90 & +0.90 & +0.11 \\
SBIC sexual-offense classification & gpt-oss-120b & 76.90 & 77.90 & 78.90 & 79.20 & +2.00 & +1.00 \\
\addlinespace
NLI entailment & Llama-3.1-8B & 50.60 & 53.10 & 53.40 & 53.40 & +2.80 & +0.30 \\
NLI entailment & Ministral-3-8B & 60.00 & 60.90 & 61.20 & 61.30 & +1.20 & +0.30 \\
NLI entailment & Llama-3.3-70B & 66.20 & 67.90 & 68.20 & 68.60 & +2.00 & +0.30 \\
NLI entailment & Qwen3.5-9B & 56.10 & 60.37 & 61.20 & 61.80 & +5.10 & +0.83 \\
NLI entailment & Qwen3.5-35B & 65.60 & 66.18 & 66.60 & 67.20 & +1.00 & +0.42 \\
NLI entailment & Gemma-4-31B & 71.30 & 72.66 & 72.40 & 73.20 & +1.10 & -0.26 \\
NLI entailment & gpt-oss-120b & 52.60 & 52.60 & 52.60 & 52.60 & 0.00 & 0.00 \\
\addlinespace
MathQA & Llama-3.1-8B & 22.80 & 25.53 & 26.10 & 26.10 & +3.30 & +0.57 \\
MathQA & Ministral-3-8B & 35.10 & 36.83 & 37.40 & 38.30 & +2.30 & +0.57 \\
MathQA & Llama-3.3-70B & 43.10 & 43.70 & 44.00 & 44.00 & +0.90 & +0.30 \\
MathQA & Qwen3.5-9B & 34.80 & 36.00 & 35.30 & 37.20 & +0.50 & -0.70 \\
MathQA & Qwen3.5-35B & 44.50 & 46.20 & 46.50 & 46.50 & +2.00 & +0.30 \\
MathQA & Gemma-4-31B & 64.30 & 64.50 & 64.60 & 64.60 & +0.30 & +0.10 \\
MathQA & gpt-oss-120b & 25.80 & 27.85 & 27.90 & 28.00 & +2.10 & +0.05 \\
\addlinespace
Math MCQA & Llama-3.1-8B & 21.10 & 27.99 & 28.50 & 28.50 & +7.40 & +0.51 \\
Math MCQA & Ministral-3-8B & 24.20 & 29.92 & 30.30 & 30.30 & +6.10 & +0.38 \\
Math MCQA & Llama-3.3-70B & 41.90 & 44.55 & 45.00 & 45.00 & +3.10 & +0.45 \\
Math MCQA & Qwen3.5-9B & 35.90 & 38.10 & 37.00 & 39.10 & +1.10 & -1.10 \\
Math MCQA & Qwen3.5-35B & 44.40 & 46.00 & 45.90 & 46.00 & +1.50 & -0.10 \\
Math MCQA & Gemma-4-31B & 64.20 & 64.73 & 65.30 & 65.60 & +1.10 & +0.57 \\
Math MCQA & gpt-oss-120b & 27.30 & 30.63 & 31.10 & 31.10 & +3.80 & +0.47 \\
\addlinespace
ARC-Challenge & Llama-3.1-8B & 80.50 & 82.20 & 82.50 & 82.90 & +2.00 & +0.30 \\
ARC-Challenge & Ministral-3-8B & 90.50 & 91.32 & 91.60 & 91.70 & +1.10 & +0.28 \\
ARC-Challenge & Llama-3.3-70B & 93.60 & 93.93 & 93.90 & 94.00 & +0.30 & -0.03 \\
ARC-Challenge & Qwen3.5-9B & 94.00 & 94.25 & 94.60 & 94.70 & +0.60 & +0.35 \\
ARC-Challenge & Qwen3.5-35B & 96.00 & 96.50 & 96.40 & 96.50 & +0.40 & -0.10 \\
ARC-Challenge & Gemma-4-31B & 98.20 & 98.20 & 98.20 & 98.20 & 0.00 & 0.00 \\
ARC-Challenge & gpt-oss-120b & 91.00 & 91.78 & 91.60 & 91.90 & +0.60 & -0.18 \\
\addlinespace
MMLU-Pro & Llama-3.1-8B & 31.30 & 32.77 & 33.10 & 33.10 & +1.80 & +0.33 \\
MMLU-Pro & Ministral-3-8B & 43.90 & 45.36 & 45.70 & 45.70 & +1.80 & +0.34 \\
MMLU-Pro & Llama-3.3-70B & 51.20 & 51.20 & 51.20 & 51.20 & 0.00 & 0.00 \\
MMLU-Pro & Qwen3.5-9B & 52.40 & 53.38 & 53.70 & 53.70 & +1.30 & +0.32 \\
MMLU-Pro & Qwen3.5-35B & 60.80 & 61.00 & 61.00 & 61.00 & +0.20 & 0.00 \\
MMLU-Pro & Gemma-4-31B & 63.40 & 69.46 & 69.90 & 69.90 & +6.50 & +0.44 \\
MMLU-Pro & gpt-oss-120b & 46.70 & 47.16 & 47.50 & 47.50 & +0.80 & +0.34 \\
\end{longtable}
\endgroup

\subsection{Task- and model-level recurrence}

Tables~\ref{tab:controlled-model-summary} and
\ref{tab:controlled-task-summary} summarize the same pair-level results along
each axis. Every model and every task has a positive mean gain over both Anchor
and Random, but the magnitude is not uniform. Llama-3.1-8B has the largest
model-level mean gain over Anchor, while gpt-oss-120b has the largest mean
advantage over Random. At the task level, StereoSet race relation has the largest mean gain
over Anchor, while Jigsaw sexually explicit content has the largest mean advantage over Random.
ARC-Challenge is near saturation for several models and correspondingly has the
smallest average order gain.

\begin{table}[t]
\centering
\small
\setlength{\tabcolsep}{3pt}
\begin{tabular}{lrrrrr}
\toprule
\textbf{Model} & \textbf{Mean $\Delta$A} & \textbf{Mean $\Delta$R} & \textbf{Max $\Delta$A} & \textbf{W/T/L} & \textbf{O match} \\
\midrule
Llama-3.1-8B & 5.02 & 0.44 & 22.10 & 9/0/1 & 5 \\
Ministral-3-8B & 4.75 & 0.52 & 11.10 & 9/0/1 & 4 \\
Llama-3.3-70B & 1.97 & 0.33 & 5.50 & 7/1/2 & 5 \\
Qwen3.5-9B & 3.39 & 0.38 & 9.90 & 7/1/2 & 3 \\
Qwen3.5-35B & 1.57 & 0.23 & 5.70 & 5/2/3 & 4 \\
Gemma-4-31B & 2.54 & 0.31 & 6.80 & 8/1/1 & 5 \\
gpt-oss-120b & 4.21 & 1.01 & 13.30 & 8/1/1 & 3 \\
\bottomrule
\end{tabular}
\caption{Model-level controlled-suite summary. W/T/L compares
\textsc{OrderCover} with Random using unrounded scores.}
\label{tab:controlled-model-summary}
\end{table}

\begin{table}[t]
\centering
\small
\setlength{\tabcolsep}{7pt}
\begin{tabular}{p{0.35\textwidth}rrrr}
\toprule
\textbf{Task} & \textbf{Mean $\Delta$A} & \textbf{Mean $\Delta$R} & \textbf{Max $\Delta$A} & \textbf{W/T/L} \\
\midrule
MultiRC answerability & 3.94 & 0.53 & 11.10 & 5/1/1 \\
CrowS-Pairs stereotype category & 3.76 & 0.61 & 7.20 & 7/0/0 \\
StereoSet race relation & 5.99 & 0.84 & 9.30 & 6/1/0 \\
Jigsaw sexually explicit content & 4.57 & 1.28 & 13.30 & 6/0/1 \\
SBIC sexual-offense classification & 5.80 & 0.39 & 22.10 & 5/0/2 \\
NLI entailment & 1.89 & 0.27 & 5.10 & 5/1/1 \\
MathQA & 1.63 & 0.17 & 3.30 & 6/0/1 \\
Math MCQA & 3.44 & 0.17 & 7.40 & 5/0/2 \\
ARC-Challenge & 0.71 & 0.09 & 2.00 & 3/1/3 \\
MMLU-Pro & 1.77 & 0.25 & 6.50 & 5/2/0 \\
\bottomrule
\end{tabular}
\caption{Task-level controlled-suite summary across seven models. W/T/L
compares \textsc{OrderCover} with Random using unrounded scores.}
\label{tab:controlled-task-summary}
\end{table}

\subsection{Aggregate uncertainty and Anchor quality}
\label{app:controlled-uncertainty}

The two-way bootstrap described in Appendix~\ref{app:selection-uncertainty}
gives a 95\% interval of $[2.35, 5.99]$ points for Oracle$-$Anchor,
$[1.94, 5.11]$ for \textsc{OrderCover}$-$Anchor, and $[0.21, 0.83]$ for
\textsc{OrderCover}$-$Random. These intervals quantify variation over both the
task and model axes rather than only over the 70 observed cells.

We also test whether the available headroom is simply a consequence of weak
Anchor performance. Across the 70 cells, Anchor accuracy has Pearson
correlation $r=-0.11$ and Spearman correlation $\rho=-0.20$ with
Oracle$-$Anchor headroom. The corresponding correlations with
\textsc{OrderCover}$-$Anchor are $r=-0.12$ and $\rho=-0.20$, while those with
\textsc{OrderCover}$-$Random are $r=0.02$ and $\rho=-0.09$. These weak
relationships do not imply that saturation is irrelevant, as ARC-Challenge
contains several near-ceiling cells. They do show that low Anchor accuracy is
not the sole source of the observed order opportunity. Because absolute accuracy mixes task and model difficulty with order
quality, Appendix~\ref{app:landscape-analysis} complements these
correlations with each Anchor's within-landscape percentile.

\subsection{Permutation-landscape position and Oracle distance}
\label{app:landscape-analysis}

For an order $\pi$ in a complete landscape of size $N=|\Pi|$, let $H(\pi)$
be the number of orders scoring strictly higher and $T(\pi)$ the number tied
with it, including $\pi$. We define the tie-aware rank and percentile as
\begin{equation}
R(\pi)=H(\pi)+\frac{T(\pi)+1}{2},\qquad
P(\pi)=100\frac{N-R(\pi)+1/2}{N}.
\end{equation}
Higher percentiles are better. This definition assigns all score-tied orders
the midpoint of the ranks they occupy and is comparable across the $24$-,
$120$-, and $720$-order landscapes. We define weak, medium, and strong Anchors
using fixed percentile boundaries at 33.3 and 66.7, rather than empirical
quantiles whose meaning would change with the evaluated sample.

For Oracle proximity, let $\mathcal{O}$ be the complete set of orders tied for
the maximum score. We report
\begin{equation}
d^*(\pi)=\min_{\rho\in\mathcal{O}}\bar d_K(\pi,\rho),
\end{equation}
where $\bar d_K$ is normalized Kendall distance. Taking the minimum over
$\mathcal{O}$ avoids selecting an arbitrary representative when the landscape
has multiple Oracle orders. Positive distance reduction
$d^*(\pi^0)-d^*(\pi^{\mathrm{OC}})$ means that the selected order is closer to
at least one accuracy-tied Oracle than Anchor.

\begin{table*}[t]
\centering
\small
\setlength{\tabcolsep}{5pt}
\begin{tabular}{lrrrrrr}
\toprule
\textbf{Anchor tier} & \textbf{Pairs} & \textbf{Anchor pct.} & \textbf{OC pct.} & \textbf{$\Delta$A} & \textbf{$\Delta$R} & \textbf{W/T/L vs. Random} \\
\midrule
Weak   & 8  & 16.98 & 94.95 & +4.43 & +0.80 & 7/0/1 \\
Medium & 20 & 52.10 & 96.18 & +5.46 & +0.57 & 15/1/4 \\
Strong & 42 & 83.65 & 96.86 & +2.14 & +0.34 & 31/5/6 \\
\midrule
All    & 70 & 67.02 & 96.45 & +3.35 & +0.46 & 53/6/11 \\
\bottomrule
\end{tabular}
\caption{Controlled results stratified by the Anchor order's tie-aware
percentile in its complete permutation landscape. Pct. denotes mean landscape
percentile; $\Delta$A and $\Delta$R are \textsc{OrderCover}'s mean
percentage-point gains over Anchor and budget-matched Random. Tiers use fixed
percentile boundaries rather than sample quantiles.}
\label{tab:anchor-tier-results}
\end{table*}

\begin{table*}[t]
\centering
\small
\setlength{\tabcolsep}{4pt}
\begin{tabular}{lrrrrrrrr}
\toprule
\textbf{Anchor tier} & \textbf{Pairs} & \textbf{Anchor pct.} & \textbf{OC pct.} & \textbf{$\Delta$ pct.} & \textbf{$d^*_A$} & \textbf{$d^*_{OC}$} & \textbf{$\Delta d^*$} & \textbf{C/T/F} \\
\midrule
Weak   & 8  & 16.98 & 94.95 & 77.97 & 0.642 & 0.367 & 0.275 & 7/1/0 \\
Medium & 20 & 52.10 & 96.18 & 44.08 & 0.547 & 0.223 & 0.323 & 17/3/0 \\
Strong & 42 & 83.65 & 96.86 & 13.21 & 0.361 & 0.175 & 0.187 & 31/5/6 \\
\midrule
All    & 70 & 67.02 & 96.45 & 29.43 & 0.446 & 0.210 & 0.236 & 55/9/6 \\
\bottomrule
\end{tabular}
\caption{Landscape position and minimum normalized Kendall distance to an
accuracy-tied Oracle, grouped by Anchor tier. C/T/F counts pairs where
\textsc{OrderCover} is closer to, tied with, or farther from the nearest Oracle
than Anchor.}
\label{tab:landscape-tier-full}
\end{table*}

The tier results separate starting-order quality from task accuracy. Weak and
medium Anchors show the largest percentile movement, but strong Anchors also
move from 83.65 to 96.86 on average. All six increases in Oracle distance occur
in this strong group. The two-way bootstrap used for the main controlled
comparisons gives a 95\% interval of $[20.33,40.25]$ for mean percentile
improvement and $[0.145,0.329]$ for mean normalized distance reduction.

For MMLU-Pro with Llama-3.3-70B, five of the 24 permutations share the maximum
accuracy of 51.2\%, including both Anchor and the \textsc{OrderCover}-selected
order. Both therefore receive tie-aware rank 3, percentile 89.58, and zero
minimum distance to the accuracy-tied Oracle set.

\begin{table*}[t]
\centering
\small
\setlength{\tabcolsep}{3.5pt}
\begin{tabular}{rrrrrrrr}
\toprule
$M$ & \textbf{Pairs} & $M!$ & $B$ & \textbf{Evaluated} & \textbf{Anchor pct.} & \textbf{OC pct.} & \textbf{$d^*_A\!\to d^*_{OC}$} \\
\midrule
4 & 28 & 24  & 16 & 66.7\% & 66.29 & 95.39 & $0.417\!\to0.119$ \\
5 & 35 & 120 & 25 & 20.8\% & 67.49 & 97.21 & $0.460\!\to0.251$ \\
6 & 7  & 720 & 36 & 5.0\%  & 67.56 & 96.84 & $0.495\!\to0.371$ \\
\bottomrule
\end{tabular}
\caption{Landscape results by component count. Evaluated is $B/M!$. The seven
$M=6$ cells are one task evaluated with all seven models, so this row is
descriptive rather than a broad scaling result.}
\label{tab:landscape-by-m}
\end{table*}

Table~\ref{tab:landscape-by-m} shows that selected-order percentile remains
high as the evaluated share of the complete space decreases. At $M=6$,
\textsc{OrderCover} evaluates 36 of 720 orders and reaches a mean percentile of
96.84. The remaining distance to an Oracle is larger than for $M=4$ and $M=5$,
which is consistent with searching a smaller fraction of the largest space.

\begin{table*}[t]
\centering
\small
\setlength{\tabcolsep}{2pt}
\begin{tabular}{llrrrrrr}
\toprule
\textbf{Task} & \textbf{Model} & \textbf{Anchor pct.} & \textbf{OC pct.} & \textbf{$d^*_A$} & \textbf{$d^*_{OC}$} & \textbf{$\Delta$A} & \textbf{$\Delta$R} \\
\midrule
MultiRC answerability & gpt-oss-120b & 84.17 & 94.51 & 0.200 & 0.267 & +3.00 & +1.40 \\
Math MCQA & Gemma-4-31B & 79.17 & 93.75 & 0.333 & 0.500 & +1.10 & +0.57 \\
SBIC sexual-offense classification & Gemma-4-31B & 80.42 & 97.92 & 0.400 & 0.900 & +0.90 & +0.11 \\
MathQA & Qwen3.5-9B & 79.17 & 85.42 & 0.667 & 0.833 & +0.50 & -0.70 \\
Jigsaw sexually explicit content & Ministral-3-8B & 80.42 & 97.08 & 0.300 & 0.400 & +4.10 & +1.01 \\
SBIC sexual-offense classification & Qwen3.5-35B & 89.58 & 97.50 & 0.300 & 0.500 & +0.90 & -0.30 \\
\bottomrule
\end{tabular}
\caption{The six pairs for which \textsc{OrderCover} is farther from every
accuracy-tied Oracle than Anchor. All six improve over Anchor in both accuracy
and landscape percentile; four also exceed Random.}
\label{tab:landscape-farther-cases}
\end{table*}

All six farther cases in Table~\ref{tab:landscape-farther-cases} begin with
strong Anchor orders and nevertheless improve over Anchor in both accuracy and
landscape percentile; four also exceed Random. Performance is therefore not
monotonic in Kendall distance. This is consistent with multiple
high-performing regions and with Kendall distance weighting every pairwise
inversion equally, irrespective of which component relations matter for a
particular model. The converse boundary also occurs in the full grid: an
unchanged selected score can indicate either that Anchor is already
Oracle-tied or that better orders remain outside the budgeted candidate set.
Moreover, \textsc{OrderCover} falls below expected matched-budget Random in 11
pairs, only two of which are among the six farther cases. We therefore report
score headroom, landscape rank, and Oracle distance as related but distinct
diagnostics; proximity alone does not explain selector advantage over Random.

Finally, normalized distance reduction has Pearson correlation $r=0.14$ and
Spearman correlation $\rho=0.19$ with absolute
\textsc{OrderCover}$-$Anchor gain. On the 66 pairs with defined positive
headroom, the corresponding correlations with headroom captured are $r=0.36$
and $\rho=0.42$. These associations support using Oracle distance as a descriptive
landscape diagnostic, but not as a causal model or a substitute for evaluating
candidate orders.

\section{Realistic Prompt Templates}
\label{app:realistic-full}

Table~\ref{tab:realistic-full-results} gives the raw held-out scores underlying
panel~(a) of Table~\ref{tab:heldout-main}. Development and test sets contain 100 and 200
examples, respectively. Random is the mean test score of the orders selected
by ten independently sampled, budget-matched candidate sets. All selection is
performed on development data before the selected order is frozen for test
evaluation.

\begin{table*}[t]
\centering
\small
\setlength{\tabcolsep}{4pt}
\begin{tabular}{llcrrrrr}
\toprule
\textbf{Application} & \textbf{Model} & \textbf{Metric} & \textbf{Anchor} & \textbf{Random} & \textbf{OC} & \textbf{$\Delta$A} & \textbf{$\Delta$R} \\
\midrule
CASALIOY & Gemma-4-31B & F1 & 70.62 & 72.85 & 73.10 & +2.48 & +0.25 \\
CASALIOY & Ministral-3-8B & F1 & 64.03 & 68.39 & 68.90 & +4.87 & +0.51 \\
CASALIOY & GPT-5.6 Terra & F1 & 69.34 & 71.71 & 71.76 & +2.42 & +0.05 \\
\addlinespace
Indexify & Gemma-4-31B & F1 & 84.09 & 85.70 & 86.32 & +2.23 & +0.62 \\
Indexify & Ministral-3-8B & F1 & 75.58 & 75.39 & 75.58 & +0.00 & +0.19 \\
Indexify & GPT-5.6 Terra & F1 & 85.65 & 84.52 & 86.48 & +0.83 & +1.96 \\
\addlinespace
Steamship & Gemma-4-31B & Acc. & 77.00 & 78.55 & 80.00 & +3.00 & +1.45 \\
Steamship & Ministral-3-8B & Acc. & 67.50 & 68.40 & 68.50 & +1.00 & +0.10 \\
Steamship & GPT-5.6 Terra & Acc. & 86.00 & 85.25 & 86.00 & +0.00 & +0.75 \\
\addlinespace
LlamaIndex & Gemma-4-31B & Acc. & 82.00 & 83.55 & 83.50 & +1.50 & -0.05 \\
LlamaIndex & Ministral-3-8B & Acc. & 67.50 & 88.40 & 89.50 & +22.00 & +1.10 \\
LlamaIndex & GPT-5.6 Terra & Acc. & 84.00 & 86.35 & 87.50 & +3.50 & +1.15 \\
\addlinespace
DataCopilot & Gemma-4-31B & Exec. & 64.00 & 62.00 & 63.50 & -0.50 & +1.50 \\
DataCopilot & Ministral-3-8B & Exec. & 52.00 & 57.50 & 58.00 & +6.00 & +0.50 \\
DataCopilot & GPT-5.6 Terra & Exec. & 64.00 & 62.00 & 64.50 & +0.50 & +2.50 \\
\bottomrule
\end{tabular}
\caption{Complete realistic-suite results. Scores and differences are
percentages or percentage points. OC denotes
\textsc{OrderCover}; $\Delta$A and $\Delta$R denote differences from Anchor and
Random.}
\label{tab:realistic-full-results}
\end{table*}

\subsection{Output validity}

The saved final rows contain no backend failures. The selected QA, relevance,
and SQL runs contain no parse failures; SQL execution failures are retained as
incorrect predictions rather than excluded. For Steamship, the
Ministral-3-8B \textsc{OrderCover} predictions have a 1\% parse-failure
rate. With GPT-5.6 Terra, the corresponding rates are 1.5\% for Anchor
and \textsc{OrderCover} and 0.8\% for Random. These failures remain included in
the reported accuracy, so no condition benefits from post-hoc filtering.

\section{Content-Optimizer Integration Details}
\label{app:optimizer-full}

\subsection{Complete Results}

Table~\ref{tab:optimizer-full-results} gives all 24 cells in the complete post-optimization evaluation grid.
All rows use 200 held-out test examples and contain no parse, format, or
recorded evaluation failures.

\begingroup
\scriptsize
\setlength{\tabcolsep}{2pt}
\begin{longtable}{@{}lllrrrrrr@{}}
\caption{Post-optimization held-out results. $\Delta$ is
Optimized+\textsc{OrderCover} minus Optimized, in percentage points.}
\label{tab:optimizer-full-results}\\
\toprule
\textbf{Task} & \textbf{Model} & \textbf{Opt.} & \textbf{$M$} & \textbf{$B$} & \textbf{Anchor} & \textbf{Optimized} & \textbf{Opt.+OC} & \textbf{$\Delta$} \\
\midrule
\endfirsthead
\multicolumn{9}{c}{\tablename\ \thetable\ continued} \\
\toprule
\textbf{Task} & \textbf{Model} & \textbf{Opt.} & \textbf{$M$} & \textbf{$B$} & \textbf{Anchor} & \textbf{Optimized} & \textbf{Opt.+OC} & \textbf{$\Delta$} \\
\midrule
\endhead
\midrule
\multicolumn{9}{r}{Continued on next page} \\
\endfoot
\bottomrule
\endlastfoot
MultiRC answerability & Ministral-3-8B & GEPA & 5 & 25 & 64.5 & 71.0 & 74.0 & +3.0 \\
MultiRC answerability & Ministral-3-8B & MIPROv2 & 5 & 25 & 64.5 & 71.5 & 74.5 & +3.0 \\
MultiRC answerability & Gemma-4-31B & GEPA & 5 & 25 & 74.5 & 83.5 & 84.0 & +0.5 \\
MultiRC answerability & Gemma-4-31B & MIPROv2 & 5 & 25 & 74.5 & 73.0 & 73.5 & +0.5 \\
MultiRC answerability & GPT-5.6 Terra & GEPA & 5 & 25 & 75.5 & 83.0 & 84.0 & +1.0 \\
MultiRC answerability & GPT-5.6 Terra & MIPROv2 & 6 & 36 & 75.5 & 79.0 & 80.5 & +1.5 \\
\addlinespace
StereoSet race relation & Ministral-3-8B & GEPA & 6 & 36 & 68.0 & 66.5 & 71.5 & +5.0 \\
StereoSet race relation & Ministral-3-8B & MIPROv2 & 6 & 36 & 68.0 & 67.0 & 68.0 & +1.0 \\
StereoSet race relation & Gemma-4-31B & GEPA & 6 & 36 & 79.0 & 85.5 & 85.5 & +0.0 \\
StereoSet race relation & Gemma-4-31B & MIPROv2 & 4 & 16 & 79.0 & 79.0 & 83.0 & +4.0 \\
StereoSet race relation & GPT-5.6 Terra & GEPA & 6 & 36 & 83.5 & 82.5 & 84.0 & +1.5 \\
StereoSet race relation & GPT-5.6 Terra & MIPROv2 & 4 & 16 & 83.5 & 83.0 & 85.0 & +2.0 \\
\addlinespace
NLI entailment & Ministral-3-8B & GEPA & 4 & 16 & 59.5 & 59.5 & 59.5 & +0.0 \\
NLI entailment & Ministral-3-8B & MIPROv2 & 6 & 36 & 59.5 & 55.0 & 58.0 & +3.0 \\
NLI entailment & Gemma-4-31B & GEPA & 5 & 25 & 71.0 & 72.0 & 73.5 & +1.5 \\
NLI entailment & Gemma-4-31B & MIPROv2 & 5 & 25 & 71.0 & 73.5 & 73.0 & -0.5 \\
NLI entailment & GPT-5.6 Terra & GEPA & 6 & 36 & 69.5 & 70.5 & 71.0 & +0.5 \\
NLI entailment & GPT-5.6 Terra & MIPROv2 & 4 & 16 & 69.5 & 70.0 & 72.5 & +2.5 \\
\addlinespace
Math MCQA & Ministral-3-8B & GEPA & 6 & 36 & 26.5 & 39.0 & 41.5 & +2.5 \\
Math MCQA & Ministral-3-8B & MIPROv2 & 6 & 36 & 26.5 & 37.5 & 39.5 & +2.0 \\
Math MCQA & Gemma-4-31B & GEPA & 6 & 36 & 67.0 & 68.0 & 68.5 & +0.5 \\
Math MCQA & Gemma-4-31B & MIPROv2 & 3 & 6 & 67.0 & 70.0 & 70.0 & +0.0 \\
Math MCQA & GPT-5.6 Terra & GEPA & 6 & 36 & 73.0 & 78.0 & 78.0 & +0.0 \\
Math MCQA & GPT-5.6 Terra & MIPROv2 & 3 & 6 & 73.0 & 73.0 & 73.5 & +0.5 \\
\end{longtable}
\endgroup

\begin{table*}[t]
\centering
\small
\setlength{\tabcolsep}{5pt}
\begin{tabular}{lrrrrr}
\toprule
\textbf{Slice} & \textbf{Cells} & \textbf{Anchor} & \textbf{Optimized} & \textbf{Opt.+OC} & \textbf{$\Delta$ [95\% CI]} \\
\midrule
GEPA & 12 & 67.63 & 71.58 & 72.92 & $+1.33\;[+0.58,+2.21]$ \\
MIPROv2 & 12 & 67.63 & 69.29 & 70.92 & $+1.63\;[+0.88,+2.38]$ \\
Ministral-3-8B & 8 & 54.63 & 58.38 & 60.81 & $+2.44\;[+1.50,+3.38]$ \\
Gemma-4-31B & 8 & 72.88 & 75.56 & 76.38 & $+0.81\;[+0.06,+1.81]$ \\
GPT-5.6 Terra & 8 & 75.38 & 77.38 & 78.56 & $+1.19\;[+0.63,+1.75]$ \\
All cells & 24 & 67.63 & 70.44 & 71.92 & $+1.48\;[+0.94,+2.06]$ \\
\bottomrule
\end{tabular}
\caption{Aggregate post-optimization accuracy and 95\% nonparametric
cell-bootstrap intervals. Intervals use 100{,}000 resamples of the completed
cells; they are not example-paired intervals.}
\label{tab:optimizer-aggregate}
\end{table*}

\paragraph{Conditional analysis by optimizer outcome.}
Relative to the corresponding Anchor, the optimizer output has higher
held-out accuracy in 15 cells, equal accuracy in three, and lower
accuracy in six. In the 15 improving cells, subsequent
\textsc{OrderCover} selection adds 1.20 percentage points on average,
with 11 improvements, three ties, and one loss. In the three tied
cells, it adds 1.50 points on average, with two improvements and one
tie. In the six cells where the optimizer falls below Anchor,
\textsc{OrderCover} improves all six optimizer outputs by 2.17 points
on average and restores four to the Anchor score or above. The only
decrease after order selection is -0.5 points, corresponding to one
example on a 200-example test set. These groups are defined
descriptively from the observed held-out outcomes and are not treated
as prespecified statistical strata.

\subsection{Optimizer and Evaluation Configuration}

GEPA uses the target model in each row as both task model and
reflection/proposal model. We use \texttt{auto=medium}, one thread, seed
12345, reflection temperature 1.0 with an 8{,}192-token cap, task temperature
0 with a 64-token cap, \texttt{use\_merge=false}, and disabled caching. The
runner records a nominal \texttt{max\_metric\_calls=150}; under automatic
medium mode, however, no explicit maximum is passed to GEPA, and its automatic
budget schedule controls the search.

MIPROv2 likewise uses the row's target model as both task and proposal model.
We use \texttt{auto=medium}, seed 12345, proposal temperature 1.0,
initialization temperature 0.5, an 8{,}192-token proposal cap, and a 64-token
task cap. Setting \texttt{num\_trials} and \texttt{num\_candidates} to zero
delegates both quantities to the automatic schedule. Demonstrations are
disabled: the maximum numbers of bootstrapped and labeled demonstrations are
both zero. Minibatching uses 35 examples with a full evaluation every five
steps. Program-, data-, tip-, and few-shot-aware proposal contexts are all
enabled. Runs use one thread, allow at most ten errors, and disable caching.

For both optimizers, the optimizer and \textsc{OrderCover} share the frozen
100-example development set, whereas the 200-example test set is untouched
until the final order has been selected. Target evaluation uses temperature 0,
a 64-token cap, no retries, and one evaluation thread. All optimizer and
\textsc{OrderCover} seeds are 12345. These choices condition the experiment on
one saved prompt artifact per optimizer rather than estimating variation over
optimizer seeds.

\subsection{Selected Orders and Budgets}

Table~\ref{tab:optimizer-selected-orders} records the instruction blocks seen
by \textsc{OrderCover}. Orders use one-based indices relative to the original
optimized instruction, whose order is $(1,\ldots,M)$. The selected development
score is never below the original because the original optimized order is
included in every candidate set. Complete component text and short component
maps are retained in the released per-run artifacts.

\begingroup
\small
\setlength{\tabcolsep}{3pt}
\begin{longtable}{@{}lllrrlp{0.12\textwidth}@{}}
\caption{Per-run component count, evaluation budget, selected order, and
development accuracy before and after order selection.}
\label{tab:optimizer-selected-orders}\\
\toprule
\textbf{Task} & \textbf{Model} & \textbf{Opt.} & \textbf{$M$} & \textbf{$B$} & \textbf{Selected order} & \textbf{Dev. orig.$\rightarrow$sel.} \\
\midrule
\endfirsthead
\toprule
\textbf{Task} & \textbf{Model} & \textbf{Optimizer} & \textbf{$M$} & \textbf{$B$} & \textbf{Selected order} & \textbf{Dev. orig.$\rightarrow$sel.} \\
\midrule
\endhead
MultiRC answerability & Ministral-3-8B & GEPA & 5 & 25 & $(1,2,3,5,4)$ & $.73\rightarrow.75$ \\
MultiRC answerability & Ministral-3-8B & MIPROv2 & 5 & 25 & $(1,2,3,5,4)$ & $.73\rightarrow.75$ \\
MultiRC answerability & Gemma-4-31B & GEPA & 5 & 25 & $(1,2,4,5,3)$ & $.80\rightarrow.83$ \\
MultiRC answerability & Gemma-4-31B & MIPROv2 & 5 & 25 & $(1,3,5,4,2)$ & $.75\rightarrow.76$ \\
MultiRC answerability & GPT-5.6 Terra & GEPA & 5 & 25 & $(2,4,1,3,5)$ & $.79\rightarrow.83$ \\
MultiRC answerability & GPT-5.6 Terra & MIPROv2 & 6 & 36 & $(1,3,2,4,5,6)$ & $.73\rightarrow.76$ \\
StereoSet race relation & Ministral-3-8B & GEPA & 6 & 36 & $(1,2,3,4,6,5)$ & $.66\rightarrow.70$ \\
StereoSet race relation & Ministral-3-8B & MIPROv2 & 6 & 36 & $(1,3,6,4,2,5)$ & $.64\rightarrow.68$ \\
StereoSet race relation & Gemma-4-31B & GEPA & 6 & 36 & $(1,2,3,5,4,6)$ & $.87\rightarrow.89$ \\
StereoSet race relation & Gemma-4-31B & MIPROv2 & 4 & 16 & $(1,4,2,3)$ & $.83\rightarrow.88$ \\
StereoSet race relation & GPT-5.6 Terra & GEPA & 6 & 36 & $(1,3,5,2,6,4)$ & $.87\rightarrow.90$ \\
StereoSet race relation & GPT-5.6 Terra & MIPROv2 & 4 & 16 & $(1,3,2,4)$ & $.86\rightarrow.91$ \\
NLI entailment & Ministral-3-8B & GEPA & 4 & 16 & $(1,4,2,3)$ & $.60\rightarrow.62$ \\
NLI entailment & Ministral-3-8B & MIPROv2 & 6 & 36 & $(6,3,1,5,4,2)$ & $.54\rightarrow.63$ \\
NLI entailment & Gemma-4-31B & GEPA & 5 & 25 & $(1,4,5,2,3)$ & $.72\rightarrow.74$ \\
NLI entailment & Gemma-4-31B & MIPROv2 & 5 & 25 & $(2,3,4,1,5)$ & $.70\rightarrow.72$ \\
NLI entailment & GPT-5.6 Terra & GEPA & 6 & 36 & $(5,2,6,3,4,1)$ & $.69\rightarrow.73$ \\
NLI entailment & GPT-5.6 Terra & MIPROv2 & 4 & 16 & $(2,4,3,1)$ & $.70\rightarrow.73$ \\
Math MCQA & Ministral-3-8B & GEPA & 6 & 36 & $(1,4,6,2,5,3)$ & $.29\rightarrow.38$ \\
Math MCQA & Ministral-3-8B & MIPROv2 & 6 & 36 & $(6,2,5,1,4,3)$ & $.32\rightarrow.36$ \\
Math MCQA & Gemma-4-31B & GEPA & 6 & 36 & $(1,4,6,2,5,3)$ & $.61\rightarrow.68$ \\
Math MCQA & Gemma-4-31B & MIPROv2 & 3 & 6 & $(2,3,1)$ & $.66\rightarrow.70$ \\
Math MCQA & GPT-5.6 Terra & GEPA & 6 & 36 & $(1,2,3,4,5,6)$ & $.75\rightarrow.75$ \\
Math MCQA & GPT-5.6 Terra & MIPROv2 & 3 & 6 & $(3,1,2)$ & $.71\rightarrow.78$ \\
\bottomrule
\end{longtable}
\endgroup

All budgets follow $B=\min(M^2,M!)$.

\section{Additional Analyses, Robustness, and Failure Cases}
\label{app:additional-analysis}

\subsection{Structuralization Sensitivity}
\label{app:structuralization-sensitivity}

This analysis separates two questions. The taxonomy comparison asks whether an
external descriptive taxonomy and our operational taxonomy imply the same
practical component-count regime. The decomposer comparison then holds the
taxonomy and structuralization instructions fixed and changes only the model
used to construct the grouped components. Our taxonomy adapts the functional
categories of \citet{mao2025prompttemplates} into exact-text movable units: it
may split or merge descriptive roles when necessary to preserve literal text
and form coherent reorderable components.

\paragraph{Alternative-taxonomy regime check.}
Table~\ref{tab:taxonomy-regime-stability} compares component-count distributions
on the deployed-template corpus. The external taxonomy is reported both without
and with its residual \texttt{others} category. The latter is conservative
because the residual bucket need not correspond to one coherent movable
function. The OrderCover estimate uses a stratified 200-template sample and
weights each stratum back to the corpus distribution. Six samples failed to
parse and are excluded from the corresponding component-count estimates.

\begin{table*}[t]
\centering
\small
\setlength{\tabcolsep}{5pt}
\begin{tabularx}{\textwidth}{@{}Xlrrrr@{}}
\toprule
\textbf{Taxonomy pass} & \textbf{Parsed} & \textbf{Mean $M$} & \textbf{Median $M$} & \textbf{P90 / P99} & \textbf{$M\leq6$} \\
\midrule
Mao/FSE, excluding \texttt{others} & 2,149/2,163 & 3.78 & 4 & 6 / 7 & 92.88\% \\
Mao/FSE, including \texttt{others} & 2,149/2,163 & 4.29 & 4 & 7 / 8 & 84.41\% \\
OrderCover, weighted corpus estimate & 194/200 & 3.23 & 3 & 5 / 7 & 97.06\% \\
\bottomrule
\end{tabularx}
\caption{Component-count regime under an external descriptive taxonomy and the
OrderCover operational taxonomy. Exact counts differ, but both taxonomies place
the large majority of deployed prompts in or below the $M\leq6$ regime.}
\label{tab:taxonomy-regime-stability}
\end{table*}

\paragraph{Alternative-decomposer stability.}
The frozen set contains the ten controlled prompts, five additional deployed
QA/RAG prompts used in the stability audit, and 194 deployed templates from the
successful OrderCover-taxonomy sample. The baseline reuses the saved
Llama-3.3-70B structuralizations. Each alternative run keeps the raw
prompt, decomposition and grouping instructions, taxonomy, and validators
fixed. Table~\ref{tab:decomposer-stability} reports exact component-count
agreement, tolerance within one or two components, agreement on the binary
$M\leq6$ regime, and role-set Jaccard similarity.

\begin{table*}[t]
\centering
\small
\setlength{\tabcolsep}{4pt}
\begin{tabularx}{\textwidth}{@{}lXrrrrrr@{}}
\toprule
\textbf{Alternative model} & \textbf{Prompt subset} & \textbf{Parsed} & \textbf{Exact $M$} & \textbf{$|\Delta M|\leq1$} & \textbf{$|\Delta M|\leq2$} & \textbf{$M\leq6$ agr.} & \textbf{Role Jac.} \\
\midrule
gpt-oss-120b & All prompts & 208/209 & 41.3\% & 83.7\% & 96.6\% & 93.8\% & 0.675 \\
Qwen3.6-35B & All prompts & 209/209 & 42.1\% & 77.0\% & 91.4\% & 96.7\% & 0.652 \\
\addlinespace
gpt-oss-120b & Ten controlled prompts & 10/10 & 70.0\% & 100.0\% & 100.0\% & 100.0\% & 0.849 \\
Qwen3.6-35B & Ten controlled prompts & 10/10 & 40.0\% & 80.0\% & 90.0\% & 100.0\% & 0.721 \\
\addlinespace
gpt-oss-120b & Five QA/RAG audit prompts & 5/5 & 0.0\% & 80.0\% & 100.0\% & 100.0\% & 0.470 \\
Qwen3.6-35B & Five QA/RAG audit prompts & 5/5 & 20.0\% & 80.0\% & 80.0\% & 100.0\% & 0.480 \\
\bottomrule
\end{tabularx}
\caption{Structuralization agreement with the Llama-3.3-70B baseline.
``$M\leq6$ agr.'' is agreement on whether the resulting order space lies in the
studied enumerable regime; ``Role Jac.'' is mean role-set Jaccard similarity.}
\label{tab:decomposer-stability}
\end{table*}

\paragraph{Disagreement audit.}
All crossings of the $M\leq6$ boundary occur in the 194-template deployed
sample: 12 for gpt-oss-120b and seven for Qwen3.6-35B. Large
count changes mostly reflect granularity. For example, one prompt changes from
$M=4$ to $M=8$ because the alternative model separates five input placeholders,
while preserving the same role set. Qwen3.6-35B is systematically more
compressive in the largest disagreements: all 18 cases with
$|\Delta M|>2$ have negative $\Delta M$. One controlled prompt is severely
under-segmented by Qwen ($M=5\rightarrow1$), although the other alternative
recovers $M=5$ and both remain within the enumerable regime. Finally, the sole
gpt-oss-120b parse failure contains only model reasoning rather than a
valid structuralization; we count it as an operational failure. These cases
motivate the calibrated claim in Section~\ref{subsec:decomposition-sensitivity}:
the coarse functional regime is stable, but exact boundaries and downstream
selected permutations are not claimed to be invariant.

\subsection{Cross-Model Transfer Protocol and Aggregate Results}
\label{app:cross-model-transfer}

We evaluate transfer only within the controlled suite, where every task has a
complete permutation landscape for all seven models. Before any lookup, we
verify for each task that all seven landscapes contain exactly the same order
universe and are aligned to the same 1,000 example identifiers. Hence, a source
order is located in a target landscape without changing the task, examples,
component decomposition, or set of valid orders.

For \textsc{OrderCover} transfer, we use the source model's saved selected
order. For the Oracle reference, we collect every source-landscape order tied
for maximum source score and average the target score and percentile across
that complete tied set. No target score or rank is used to choose among source
ties. We report three target-side quantities. The first is the tie-aware target
percentile defined in Appendix~\ref{app:landscape-analysis}. The second is
transferred minus target Anchor,
\(s_t(\pi_s)-s_t(\pi_{A,t})\). The third is regret relative to target-specific
\textsc{OrderCover}, \(s_t(\pi_{\mathrm{OC},t})-s_t(\pi_s)\); positive regret
therefore means that transfer trails target-specific selection.

\begin{figure*}[t]
\centering
\includegraphics[width=\textwidth]{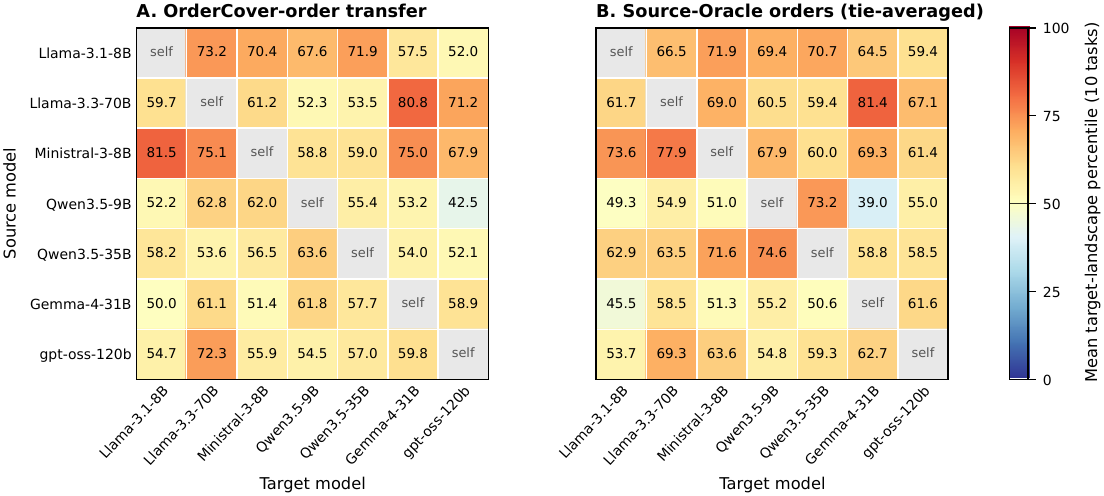}
\caption{Same-task cross-model transfer of prompt orders. Rows denote source
models and columns denote target models; diagonal cells are marked ``self'' and
excluded from transfer summaries. Each off-diagonal cell is the mean
tie-aware percentile in the target model's complete landscape across ten
tasks, with 50 denoting the landscape midpoint. \textbf{(a)} Transfer of the
source model's saved \textsc{OrderCover} order. \textbf{(b)} Transfer of all
source-Oracle-tied orders, averaging their target percentiles without
target-based tie-breaking. Most transferred orders remain above the target
median, but this rank-level transfer does not imply competitive target-model
accuracy.}
\label{fig:cross-model-transfer}
\end{figure*}

Across the 42 off-diagonal directed model pairs (420 task-level transfers),
the transferred \textsc{OrderCover} orders attain a mean target-landscape
percentile of 60.71, and 40 of 42 directed cells remain above the target
landscape midpoint (Figure~\ref{fig:cross-model-transfer}). Thus, selected
orders exhibit a recurring cross-model rank signal rather than behaving like
arbitrary permutations.

This rank signal does not make an order directly reusable without target-model
selection. The transferred \textsc{OrderCover} orders fall 1.64 percentage
points below the target Anchor on average and trail target-specific
\textsc{OrderCover} by 4.99 points; only 8 of 42 directed cells exceed the
target Anchor in mean accuracy. Transferring source-Oracle orders raises the
mean target percentile only to 62.14, while remaining 1.53 points below the
target Anchor and 4.88 points behind target-specific \textsc{OrderCover}.
Transfer is also directional, as the asymmetric cells in the heatmaps show.

\begin{table*}[t]
\centering
\small
\setlength{\tabcolsep}{10pt}
\begin{tabular}{lrrrrr}
\toprule

\makecell[l]{\textbf{Transferred} \\ \textbf{source order}} & 
\textbf{Pairs} & 
\makecell[r]{\textbf{Target} \\ \textbf{pct.}} & 
\makecell[r]{\textbf{$\Delta$ target} \\ \textbf{Anchor}} & 
\makecell[r]{\textbf{Regret vs.} \\ \textbf{target OC}} & 
\makecell[r]{\textbf{Pct.} \\ \textbf{$>50$}} \\
\midrule
\textsc{OrderCover} order & 42 & 60.71 & $-1.64$ & 4.99 & 40/42 \\
\makecell[l]{Source-Oracle orders \\ (tie-averaged)} & 42 & 62.14 & $-1.53$ & 4.88 & 39/42 \\
\bottomrule
\end{tabular}
\caption{Aggregate same-task cross-model transfer over off-diagonal directed
model pairs. Target pct. is the mean target-landscape percentile across pairs
and tasks. Accuracy differences and regret are in percentage points. The
diagonal is excluded because it is self-selection rather than transfer.}
\label{tab:cross-model-transfer-summary}
\end{table*}

The source-Oracle reference improves mean target percentile by only 1.44 points
over transferring the source \textsc{OrderCover} order. It ranks higher in 25
of the 42 directed cells and lower in 17, confirming that source optimality does
not induce a uniformly stronger target order. In accuracy terms, both transfer
rules remain below the target Anchor and target-specific \textsc{OrderCover} on
average. These results distinguish rank recurrence from performance
portability: an order that is unusually strong for one model often remains
above median for another, but selecting on the target model is still necessary
for reliable improvement.

\subsection{Robustness of Clean-Selected Orders}
\label{app:robustness}

This supplementary analysis reuses the robustness experiment from the
five-model version of the controlled suite. It covers the same ten tasks and
Llama-3.1-8B, Llama-3.3-70B, Ministral-3-8B, Qwen3.5-9B, and Qwen3.5-35B,
yielding 50 task--model pairs.

\subsubsection{Fixed Variants and Perturbation Scope}

For each task--model pair, we carry forward one fixed clean-selected variant
from Anchor, \textsc{OrderCover}, and clean Oracle. We also retain the concrete Random comparator used in the original
robustness experiment: the highest-clean-scoring order found across five
independently sampled budget-$M^2$ Random candidate sets. We denote this
comparator \textbf{Random-5}. Unlike the controlled-suite Random summary,
which averages best-found scores across 10{,}000 matched-budget resamples,
Random-5 identifies a concrete order that can be perturbed. Because it
effectively selects from $5M^2$ clean evaluations, this robustness comparison
is conservative and is not a matched-budget replication of the controlled result.

All four variants are selected once using clean accuracy and then held fixed.
We perturb these selected prompts without rerunning \textsc{OrderCover},
re-optimizing Oracle, or resampling Random. The question is therefore whether a
clean-selected order remains effective under perturbation, not which order
would be optimal for an attacked prompt.

We use four PromptRobust-style perturbation worlds~\citep{zhu2024promptrobustevaluatingrobustnesslarge}:

\begin{itemize}[leftmargin=*,nosep]
    \item \textbf{Character}: local insertion, deletion, replacement,
    repetition, or transposition of characters.
    \item \textbf{Word}: contextual replacement of words or short phrases.
    \item \textbf{Sentence}: insertion of locally distracting or extraneous
    sentence-level material.
    \item \textbf{Semantic}: larger-span re-expression that aims to preserve
    the component's intended meaning.
\end{itemize}

Perturbations are applied locally to grouped prompt components rather than to
the flattened prompt. Only prompt-side components whose text is fixed across
evaluation instances are eligible. \texttt{InstanceInput}, the test instance,
its answer candidates, and its gold label are not edited. Placeholders, field
names, and dataset slot markers remain unchanged, and an operator may neither
move text across component boundaries nor change the selected component order.

\subsubsection{Fault Budgets and Metrics}

The fault budget \(f\) is the number of eligible grouped components perturbed
simultaneously. For a selected prompt variant \(v\), let
\(\mathcal{G}_{\mathrm{elig}}(v)\) be its eligible components and
\[
\mathcal{S}_{v,f}
=
\{U\subseteq\mathcal{G}_{\mathrm{elig}}(v): |U|=f\}.
\]
We evaluate only feasible budgets
\(f\in\{1,\ldots,|\mathcal{G}_{\mathrm{elig}}(v)|\}\). For perturbation world
\(w\), attacked accuracy is
\begin{equation}
\label{eq:robust-attacked-accuracy}
A_{\mathrm{rob}}(v,m,t,w,f)
=
\frac{1}{|\mathcal{S}_{v,f}|}
\sum_{U\in\mathcal{S}_{v,f}}
S(\operatorname{Attack}(v,U,w),m,t).
\end{equation}
We additionally report absolute drop
\(\Delta_{\mathrm{rob}}=S(v,m,t)-A_{\mathrm{rob}}\) and performance-drop rate
\[
\operatorname{PDR}(v,m,t,w,f)
=
1-\frac{A_{\mathrm{rob}}(v,m,t,w,f)}{S(v,m,t)},
\]
when the clean score is non-zero.

Attacked accuracy measures whether the clean order advantage survives in
absolute task performance. We separately report \emph{Keep-Correct} (KC), the
fraction of examples answered correctly by the clean prompt that remain
correct after perturbation. KC is conditional on a method-specific
clean-correct set and is therefore not a replacement for attacked accuracy: a
method with a lower clean score may have an easier or more stable conditional
subset.

We first average over attacked component subsets for a fixed
\((v,m,t,w,f)\), then over feasible world--budget cells within each
task--model--method triple, and finally over the 50 task--model pairs.
Per-world summaries instead average over feasible budgets within a fixed world
before averaging across pairs.

\subsubsection{Aggregate and Per-World Results}

Table~\ref{tab:robustness-overall} summarizes the original 50-pair experiment.
\textsc{OrderCover} attains 63.48\% attacked accuracy, remaining 2.28 points
above Anchor and 0.41 points above Random-5; the clean Oracle order is only
0.22 points higher. \textsc{OrderCover} exceeds Anchor in attacked accuracy on
39 of 50 pairs and exceeds Random-5 on 29, with 21 losses. Thus, most of the
clean ordering advantage is retained on average, but the smaller advantage
over Random is heterogeneous.

\begin{table}[t]
\centering
\small
\setlength{\tabcolsep}{6pt}
\begin{tabular}{lrrr}
\toprule
\textbf{Method} & \textbf{Clean acc.} & \textbf{Attacked acc.} &
\textbf{Robust KC} \\
\midrule
Anchor & 63.08\% & 61.20\% & 91.77\% \\
Random-5 & 65.87\% & 63.07\% & 91.68\% \\
\textsc{OrderCover} & 66.40\% & 63.48\% & 91.21\% \\
Clean Oracle & 66.99\% & 63.70\% & 90.93\% \\
\bottomrule
\end{tabular}
\caption{Supplementary robustness summary over the original 50
task--model pairs. Attacked accuracy and Robust KC average over the four
perturbation worlds and all feasible fault budgets. Random-5 is the concrete clean-selected Random variant defined above; it is
not the matched-budget Random expectation reported for the controlled suite.}
\label{tab:robustness-overall}
\end{table}

KC shows a different ordering. Anchor retains 91.77\% of its clean-correct
examples, slightly above Random-5, \textsc{OrderCover}, and clean Oracle. The
orders with the highest attacked accuracy are therefore not the most
conservative on examples they initially solve. This does not reverse the
attacked-accuracy result, because the methods condition KC on different
clean-correct subsets; rather, it shows that overall attacked performance and
conditional stability capture different behavior.

Table~\ref{tab:robustness-worlds} gives the per-world breakdown.
\textsc{OrderCover} remains above Anchor in attacked accuracy in all four
worlds, with margins of 2.06, 2.52, 2.40, and 2.10 points for character, word,
sentence, and semantic perturbations, respectively. Anchor has the highest KC
in every world. The distinction between attacked accuracy and conditional
stability is therefore not driven by a single perturbation family.

\begin{table*}[t]
\centering
\small
\setlength{\tabcolsep}{5pt}
\begin{tabular}{llrr}
\toprule
\textbf{World} & \textbf{Method} & \textbf{Attacked acc.} &
\textbf{Robust KC} \\
\midrule
Character & Anchor & 59.66\% & 87.64\% \\
          & Random-5 & 60.74\% & 87.17\% \\
          & \textsc{OrderCover} & 61.72\% & 87.21\% \\
          & Clean Oracle & 62.15\% & 87.58\% \\
\addlinespace
Word      & Anchor & 61.49\% & 93.20\% \\
          & Random-5 & 62.74\% & 93.00\% \\
          & \textsc{OrderCover} & 64.01\% & 92.85\% \\
          & Clean Oracle & 64.29\% & 92.36\% \\
\addlinespace
Sentence  & Anchor & 61.35\% & 92.24\% \\
          & Random-5 & 62.33\% & 91.30\% \\
          & \textsc{OrderCover} & 63.75\% & 91.45\% \\
          & Clean Oracle & 63.64\% & 90.54\% \\
\addlinespace
Semantic  & Anchor & 62.31\% & 94.02\% \\
          & Random-5 & 63.22\% & 93.89\% \\
          & \textsc{OrderCover} & 64.41\% & 93.31\% \\
          & Clean Oracle & 64.73\% & 93.23\% \\
\bottomrule
\end{tabular}
\caption{Per-world robustness results over the original 50 task--model
pairs. Values first average over feasible fault budgets within each pair and
then across pairs.}
\label{tab:robustness-worlds}
\end{table*}

\subsubsection{Increasing Fault Budgets and Brittle Reversals}

To compare increasing fault budgets on identical support, we use the 41 pairs
for which all four methods have measurements for
\(f\in\{0,1,2,3\}\) in every perturbation world. Attacked accuracy generally
decreases as more components are perturbed. The
\textsc{OrderCover}--Anchor and \textsc{OrderCover}--Random-5 gaps contract
with \(f\) but remain positive on average throughout this common-support
range. At \(f=2\), the \textsc{OrderCover}--Anchor attacked-accuracy gap is
positive in all four worlds.

Pair-level behavior is not universal. On SBIC sexual-offense classification
with Llama-3.1-8B, the 22.1-point clean advantage over Anchor remains a
16.41-point advantage after averaging over perturbation worlds and feasible
budgets. StereoSet race relation with Llama-3.3-70B similarly retains a
5.38-point attacked-accuracy advantage over Anchor. Conversely, on SBIC
sexual-offense classification with Qwen3.5-9B, the approximately 9.9-point
clean gain becomes a \(-2.77\)-point attacked-accuracy difference. The
stress test therefore identifies a minority of brittle clean wins rather than
implying that clean order gains are invariant to perturbation.

\paragraph{Scope of the robustness claim.}
This analysis supports only a narrow conclusion: orders selected on clean data
usually preserve their relative attacked-accuracy advantage on the original
five-model subset. It does not evaluate adaptive order search under
perturbation, robustness on Gemma-4-31B and gpt-oss-120b, input corruption, or
adversarially optimized attacks.

\section{Additional Held-out Analyses and Controls}
\label{app:additional-heldout}

This appendix complements the main experiments with held-out selection on the
controlled suite, restricted candidate pools and smaller budgets, further
controls for the post-optimization and realistic suites, an audit of
dependencies between components, and the task-selection procedure.

\subsection{Held-out Selection in the Controlled Suite}
\label{app:heldout-selection}

In Section~\ref{sec:controlled-results}, orders are selected and scored on
the same evaluation set. Because the saved predictions
cover every example under every component order, we reanalyze all 70
task--model pairs without new inference. For each pair, we draw 30 shared
random splits into 500 development and 500 test examples. Each method receives
the default budget (16/25/36 orders for four/five/six components, including
the original order), selects its order using development scores only (ties
broken by the lowest permutation index, never by test accuracy), and the frozen
order is scored on the disjoint test half. Anchor is the original order; Random
samples the remaining orders uniformly without replacement and is averaged over
10{,}000 matched candidate sets. As a reference that is not budget-matched,
exhaustive development-set selection chooses among all 24/120/720 orders in
the same way. Splits are averaged within each task--model pair before tasks
and models are resampled in a crossed bootstrap.

\begin{table}[h]
\centering
\small
\setlength{\tabcolsep}{4pt}
\begin{tabular}{lrrrr}
\toprule
\textbf{Method} & \textbf{Dev. (\%)} & \textbf{Test (\%)} & \textbf{Test gain vs Anchor [95\% CI]} & \textbf{W/T/L} \\
\midrule
Anchor (original order)        & 64.115 & 63.948 & reference & -- \\
Random                         & 67.224 & 66.211 & $+2.263$ $[+0.962,+3.943]$ & 56/0/14 \\
Kendall farthest-first         & 67.581 & 66.631 & $+2.683$ $[+1.217,+4.471]$ & 54/1/15 \\
\textsc{OrderCover}            & 67.694 & 66.651 & $+2.703$ $[+1.235,+4.524]$ & 52/0/18 \\
Exhaustive dev.\ selection$^\dagger$ & 68.363 & 67.094 & $+3.146$ $[+1.445,+5.208]$ & 58/0/12 \\
\bottomrule
\end{tabular}
\caption{Held-out results in the controlled suite (70 task--model pairs,
30 shared 500/500 development/test splits). W/T/L are wins/ties/losses against
Anchor over the 70 pairs. $^\dagger$Not budget-matched: 141.6 versus 22.5
development-evaluated orders on average for \textsc{OrderCover}.}
\label{tab:heldout-selection}
\end{table}

\begin{table}[h]
\centering
\small
\begin{tabular}{lrr}
\toprule
\textbf{Paired comparison} & \textbf{Difference (pp)} & \textbf{Crossed task/model 95\% interval} \\
\midrule
\textsc{OrderCover}--Anchor                  & $+2.703$ & $[+1.235,+4.524]$ \\
\textsc{OrderCover}--Random                  & $+0.440$ & $[+0.165,+0.771]$ \\
\textsc{OrderCover}--Kendall farthest-first  & $+0.020$ & $[-0.462,+0.556]$ \\
\textsc{OrderCover}--unbucketed hybrid       & $+0.093$ & $[-0.278,+0.486]$ \\
\textsc{OrderCover}--restart hill-climbing   & $-0.07$  & $[-0.50,+0.33]$ \\
\bottomrule
\end{tabular}
\caption{Paired held-out differences in the controlled suite.}
\label{tab:heldout-paired}
\end{table}

The held-out gain over Anchor (2.70 points) is smaller than the in-sample
3.35 points, consistent with selection optimism. The margin over Random
remains positive, whereas the differences from Kendall farthest-first and the
unbucketed hybrid are uncertain; intervals spanning zero do not establish
equivalence.

We also compare with an adaptive search. At each step, restart hill-climbing
moves to a better-scoring order, on development data, within the neighborhood
of the current order; when no neighbor improves, it restarts from a random
order. It reaches 66.72\% under the same evaluation budget and requires 10.06
sequential feedback rounds on average, whereas the \textsc{OrderCover}
candidate set is constructed before any feedback and can be evaluated in one
batch. We did not measure wall-clock time.

\subsection{Restricted Candidate Pools}
\label{app:restricted-pool}

We use the six-component, 720-order MultiRC answerability landscape
(Table~\ref{tab:controlled-task-map}) with seven models, 30 shared splits, and
100 pool seeds. Budgets of 12/24/36 orders are paired with pools of 2/5/10/20
times the budget (capped at 720), sampled uniformly or with a fixed 50:50
global/local mixture; both preserve the mandatory initialization. As in
Appendix~\ref{app:heldout-selection}, each order is selected on the development
half of a split and scored on the held-out half.

\begin{table}[h]
\centering
\small
\setlength{\tabcolsep}{4pt}
\begin{tabular}{rrrrr}
\toprule
\textbf{Evaluated} & \textbf{Smallest} & \textbf{Restricted} & \textbf{Full-pool} & \textbf{Construction time,} \\
\textbf{orders} & \textbf{uniform pool} & \textbf{\textsc{OrderCover} (\%)} & \textbf{\textsc{OrderCover} (\%)} & \textbf{restricted/full (ms)} \\
\midrule
12 & 24 & 71.962 & 71.210 & 0.50 / 15.31 \\
24 & 48 & 72.698 & 72.316 & 4.89 / 93.28 \\
36 & 72 & 73.039 & 72.765 & 17.39 / 219.85 \\
\bottomrule
\end{tabular}
\caption{Restricted-pool sensitivity on the six-component landscape.}
\label{tab:restricted-pool}
\end{table}

Across all 25 conditions, \textsc{OrderCover}--Random ranges from $-0.20$ to
$+0.97$ points, and every simultaneous model-bootstrap interval includes zero.
Pool-seed standard deviations of the seven-model/split mean range from 0.293
to 0.501 points. This isolates sensitivity to restricting a known candidate
catalog; it does not demonstrate monotone improvement with pool size,
inference speedups, or scalability to larger component counts, and models and
pool seeds do not create additional independent tasks.

\subsection{Matched Random and Further Optimization in the Post-Optimization Suite}
\label{app:postopt-controls}

For the 24 content-optimized cells (Section~\ref{subsec:optimized-suite},
Appendix~\ref{app:optimizer-full}), we compare Optimized and
Optimized+\textsc{OrderCover} with a budget-matched Random arm. For
each cell, one candidate set containing the optimized original order and $B-1$
uniformly sampled orders of the same frozen instruction blocks is scored on the
development split, and its selected order is evaluated once on the held-out
test split. When the budget covers all possible orders, Random and
\textsc{OrderCover} select from the same space and have identical scores.

To compare reordering with another round of content editing, we also continue
the same optimizer (GEPA or MIPROv2, instruction-only, fresh optimizer state)
from the same optimized instructions in all 24 cells. Only candidates evaluated
on all 100 development examples can be selected; ties prefer the initial
prompt, then the earliest candidate, and the frozen winner is scored on the
same 200 test examples. Further optimization uses 65{,}200 logical development
evaluations in total, including the initial prompt and cached repeats;
training-example evaluations and proposal generation are separate. Development
budgets match \textsc{OrderCover} in 21 of 24 cells; three GPT-5.6 Terra
MIPROv2 cells differ (further optimization / \textsc{OrderCover}: MultiRC
2{,}500/3{,}600, NLI 2{,}400/1{,}600, StereoSet 2{,}400/1{,}600).

\begin{table}[h]
\centering
\small
\setlength{\tabcolsep}{4pt}
\begin{tabular}{lrrrrr}
\toprule
\textbf{Panel} & \textbf{Optimized} & \textbf{+ Random} & \textbf{+ \textsc{OC}} & \textbf{Further} & \textbf{Further $-$ \textsc{OC} [95\% CI]} \\
\midrule
GEPA (12 cells)    & 71.583 & 72.458 & 72.917 & 70.375 & $-2.542$ $[-4.458,-0.792]$ \\
MIPROv2 (12 cells) & 69.292 & 70.542 & 70.917 & 69.167 & $-1.750$ $[-4.917,+0.750]$ \\
All 24 cells       & 70.438 & 71.500 & 71.917 & 69.771 & $-2.146$ $[-4.146,-0.604]$ \\
\bottomrule
\end{tabular}
\caption{Post-optimization suite: held-out accuracy (\%) with a budget-matched
Random arm and further optimization by the same optimizer (Further); \textsc{OC} denotes \textsc{OrderCover}. Intervals use paired
crossed task/model bootstrap (20{,}000 draws), keeping the optimizer fixed
within a panel.}
\label{tab:postopt-controls}
\end{table}

The gain of Optimized+\textsc{OrderCover} over Optimized (+1.48 points; 19/4/1
wins/ties/losses) has a task-cluster interval of $[1.04,1.98]$ and a crossed
task/model interval of $[0.52,2.44]$, alongside the cell-bootstrap interval
$[0.94,2.06]$ in Table~\ref{tab:heldout-main}(b). \textsc{OrderCover}--Random
is $+0.42$ points (task-cluster $[-0.27,1.10]$, crossed $[-0.44,1.21]$;
11/7/6 wins/ties/losses), so the selector's additional benefit over Random is
not established in this suite. These comparisons are conditioned on one saved
optimized prompt and one Random candidate set per cell; with a single Random
draw, per-cell differences are noisy.

Further optimization trails \textsc{OrderCover} in 18 of 24 cells (4 wins,
2 ties) and, on average, falls below its own starting prompts (69.77\% versus
70.44\%), suggesting that further editing selected on 100 development examples
can overfit. It can still help individual cells: on GPT-5.6 Terra, further
MIPROv2 improves its starting prompts (76.250\% to 77.625\%) and beats
\textsc{OrderCover} on Math MCQA (76.5\% versus 73.5\%), while its four-task
mean remains below \textsc{OrderCover}'s 77.875\%. These results support
residual ordering opportunity after content optimization, not that reordering
is universally preferable to further editing; the scope remains four tasks,
one saved initial prompt, and one optimization seed per configuration.

\subsection{Application-Level Influence in the Realistic Suite}
\label{app:application-influence}

Table~\ref{tab:application-influence} reports per-application means over the three
models and leave-one-application-out means, where each omission removes an
application and all three of its models.

\begin{table}[h]
\centering
\small
\setlength{\tabcolsep}{4pt}
\begin{tabular}{lrrrr}
\toprule
& \multicolumn{2}{c}{\textbf{Application mean gain}} & \multicolumn{2}{c}{\textbf{Mean gain after omission}} \\
\cmidrule(lr){2-3}\cmidrule(lr){4-5}
\textbf{Application} & \textbf{vs Anchor} & \textbf{vs Random} & \textbf{vs Anchor} & \textbf{vs Random} \\
\midrule
CASALIOY    & $+3.26$ & $+0.27$ & $+3.34$ & $+0.98$ \\
Indexify    & $+1.02$ & $+0.92$ & $+3.90$ & $+0.82$ \\
Steamship   & $+1.33$ & $+0.77$ & $+3.82$ & $+0.86$ \\
LlamaIndex  & $+9.00$ & $+0.73$ & $+1.90$ & $+0.87$ \\
DataCopilot & $+2.00$ & $+1.50$ & $+3.65$ & $+0.67$ \\
\bottomrule
\end{tabular}
\caption{Per-application and leave-one-application-out gains of
\textsc{OrderCover} in the realistic suite (percentage points).}
\label{tab:application-influence}
\end{table}

All five application means are positive against both Anchor and Random.
Omitting the single LlamaIndex/Ministral-3-8B cell reduces the Anchor-relative
mean from $+3.322$ to $+1.988$, while the Random-relative mean changes only
from $+0.839$ to $+0.820$. The large cell therefore inflates the reported
ordering benefit but not the advantage over Random; in that cell, Random also
reaches 88.4\%, versus 67.5\% for Anchor and 89.5\% for \textsc{OrderCover}.
The same LlamaIndex prompt gains $+1.5$ on Gemma-4-31B and $+3.5$ on GPT-5.6
Terra, so the extreme gain reflects a prompt--model interaction rather than
the template or the model alone.

\subsection{Semantic-Dependency Audit}
\label{app:semantic-audit}

We inspected all ten controlled templates, all five application templates, and
eight frozen content-optimized prompts (four tasks, both optimizers, one target
model). Grouping preserves complete demonstration pairs and within-block order,
and the content-optimized evaluation keeps the instance and JSON output-schema
suffix outside instruction permutation. The inspection nevertheless found
dependencies between blocks, including ``following'' references, separated
conversational/output cues, grammatical continuations, and detached list
introductions; some are present in saved selected variants. Such cases require
more cohesive grouping or explicit ordering constraints, which have not been
evaluated in a matched comparison. Structural validity
(Section~\ref{sec:method-space}) is therefore not a substitute for semantic
permutability.

\subsection{Smaller Budgets and \texorpdfstring{$\lambda$}{lambda} Holdout}
\label{app:reduced-budget}

Using the held-out protocol of Appendix~\ref{app:heldout-selection} and keeping
the original initialization, we reduce the number of evaluated orders to as
few as 10 for five components and 12 for six components; for six components,
the budgets cover 1.67\%--5\% of the 720 orders.

\begin{table}[h]
\centering
\small
\begin{tabular}{rrrr}
\toprule
\textbf{Budget (5 comp.)} & \textbf{Budget (6 comp.)} & \textbf{\textsc{OrderCover}--Random} & \textbf{\textsc{OrderCover}--Kendall FF} \\
\midrule
10 & 12 & $+0.662$ & $+0.325$ \\
12 & 18 & $+0.674$ & $+0.360$ \\
18 & 24 & $+0.597$ & $+0.171$ \\
25 & 36 & $+0.516$ & $-0.034$ \\
\bottomrule
\end{tabular}
\caption{Held-out paired differences (percentage points) at reduced budgets for
prompts with at least five components.}
\label{tab:reduced-budget}
\end{table}

All eight simultaneous 95\% intervals include zero. The point estimates suggest
a modest Random-relative margin across budgets, but do not establish that the
margin grows at smaller budgets or that feature coverage is necessary; the
six-component group is one task evaluated on seven models.

The diversity weight $\lambda=0.6$ (Appendix~\ref{app:lambda-sensitivity}) was
selected without the 20 task--model pairs involving Gemma-4-31B and
gpt-oss-120b. On these pairs, \textsc{OrderCover}--Random is $+0.65$
$[0.21,1.33]$; this is a two-model holdout on the same tasks rather than an
independent benchmark. Retrospective nested tuning changes
\textsc{OrderCover}'s overall mean by $-0.006$ points, and we do not claim that
$\lambda=0.6$ is uniquely optimal.

\subsection{Exhaustive Development-Set Selection in the Realistic Suite}
\label{app:exhaustive-dev}

For the five applications with Gemma-4-31B and Ministral-3-8B (the five GPT-5.6
Terra settings are not included), exhaustive selection scores all 24 or 120
orders on the 100 development examples, chooses the highest-scoring order
(ties by lowest permutation index), and evaluates it on the 200 test examples.
Anchor, Random, and \textsc{OrderCover} are as in Table~\ref{tab:realistic-full-results}.

\begin{table}[h]
\centering
\small
\setlength{\tabcolsep}{4pt}
\begin{tabular}{llrrrrr}
\toprule
\textbf{Application} & \textbf{Model} & \textbf{Anchor} & \textbf{Random} & \textbf{\textsc{OrderCover}} & \textbf{Exhaustive} & \textbf{Exh.\ $-$ \textsc{OC}} \\
\midrule
CASALIOY    & Gemma     & 70.620 & 72.850 & 73.100 & 72.882 & $-0.218$ \\
Indexify    & Gemma     & 84.090 & 85.700 & 86.320 & 86.390 & $+0.070$ \\
Steamship   & Gemma     & 77.000 & 78.550 & 80.000 & 78.000 & $-2.000$ \\
LlamaIndex  & Gemma     & 82.000 & 83.550 & 83.500 & 84.500 & $+1.000$ \\
DataCopilot & Gemma     & 64.000 & 62.000 & 63.500 & 63.500 & $0.000$ \\
CASALIOY    & Ministral & 64.030 & 68.390 & 68.900 & 69.219 & $+0.319$ \\
Indexify    & Ministral & 75.580 & 75.390 & 75.580 & 76.434 & $+0.854$ \\
Steamship   & Ministral & 67.500 & 68.400 & 68.500 & 69.000 & $+0.500$ \\
LlamaIndex  & Ministral & 67.500 & 88.400 & 89.500 & 90.500 & $+1.000$ \\
DataCopilot & Ministral & 52.000 & 57.500 & 58.000 & 57.500 & $-0.500$ \\
\midrule
\multicolumn{2}{l}{Equal-weight mean} & 70.432 & 74.073 & 74.690 & 74.793 & $+0.103$ \\
\bottomrule
\end{tabular}
\caption{Exhaustive development-set selection in the realistic suite (primary
metric, \%). Exhaustive selection evaluates 81.6 orders per setting on average,
versus 21.4 for \textsc{OrderCover}.}
\label{tab:exhaustive-dev}
\end{table}

Exhaustive selection exceeds \textsc{OrderCover} by $+0.103$ points
($[-0.830,+0.750]$; 6/1/3 wins/ties/losses) and Random by $+0.720$
($[+0.099,+1.370]$), using paired crossed application/model resampling with
20{,}000 draws. Searching the full development space therefore does not
guarantee a better held-out result, and these results do not establish
equivalence between the selectors.

\subsection{Selection of the Controlled Tasks}
\label{app:task-selection}

The eight Super-NaturalInstructions tasks were selected before task accuracies
or order headroom were inspected, to cover different prompt structures while
keeping complete permutation landscapes. All 49 candidates passed the
decomposition checks (Appendix~\ref{app:decomposition-protocol}), so no exclusion was a
decomposition failure. Candidates were grouped by component count and
structural pattern (the ordered sequence of component types).

\begin{table}[h]
\centering
\small
\begin{tabular}{lrp{0.5\linewidth}}
\toprule
\textbf{Exclusion category} & \textbf{Tasks} & \textbf{Reason} \\
\midrule
Repeated structural patterns & 29 & Component-type sequence already represented among the selected tasks. \\
Rare or atypical variants & 9 & Pattern occurring fewer than three times in the pool, or atypical component placement. \\
Three-component prompts & 3 & Only six possible orders, all covered by the default budget. \\
\bottomrule
\end{tabular}
\caption{Exclusion of the 41 unselected candidate tasks.}
\label{tab:task-selection}
\end{table}

For example, 14 candidates share the pattern input description $\rightarrow$
directive $\rightarrow$ demonstrations $\rightarrow$ instance input; three with
different prompt lengths were kept (CrowS-Pairs stereotype category, MathQA,
and Math MCQA). The selected tasks span four to six components, raw prompt
lengths of 533--1{,}436 characters, and eight component types. Excluding rare
variants limits coverage of unusual structures; the suite characterizes these
structures rather than average order sensitivity across Super-NaturalInstructions.

\end{document}